\documentclass[10pt,twocolumn,letterpaper]{article}

\usepackage[pagenumbers]{cvpr} %
\usepackage{multirow}

\usepackage{float}

\definecolor{cvprblue}{rgb}{0.21,0.49,0.74}
\usepackage[pagebackref,breaklinks,colorlinks,allcolors=cvprblue]{hyperref}
\usepackage{booktabs}
\usepackage{makecell}
\usepackage{graphicx}
\usepackage{arydshln}
\def\confName{CVPR}
\def\confYear{2027}

\title{EgoWearGen: Egocentric Video Generation for Diverse Wearable Cameras from Third-Person Videos
}

\author{
Gen Li$^{1,2*}$\hspace{0.7em}Jian Wang$^{2}$\hspace{0.7em}Chengan He$^{2}$\hspace{0.7em}Taein Kwon$^{2}$\hspace{0.7em}Federica Bogo$^{1,2}$\hspace{0.7em}Siyu Tang$^{1}$\hspace{0.7em}Javier Romero$^{2}$ \vspace{0.3em} \\
{\normalsize $^1$ETH Zurich \quad $^2$Meta}
\\
{\normalsize \url{https://egoweargen.github.io/}}
}
\begin{document}

\twocolumn[{%
\renewcommand\twocolumn[1][]{#1}%
\maketitle
\begin{center}
    \centering
    \vspace{-4mm}
    \captionsetup{type=figure}
    \includegraphics[width=\textwidth, height=7cm]{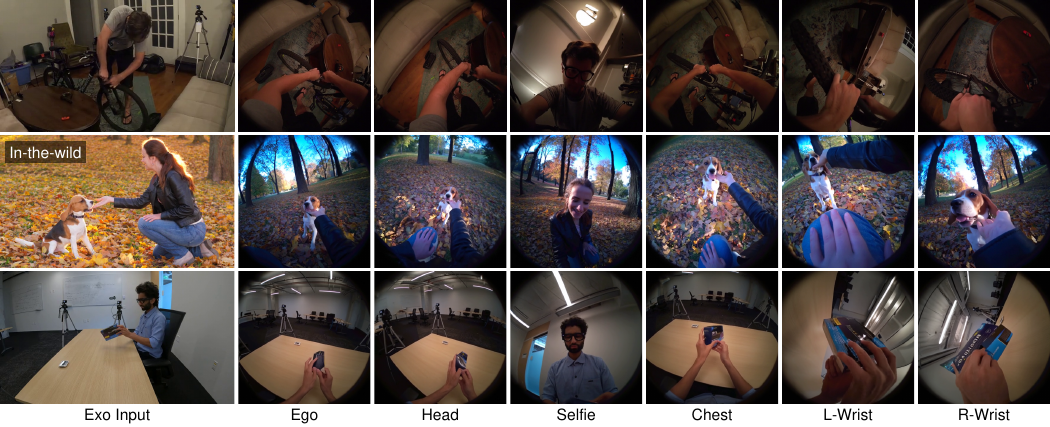}
    \vspace{-7mm}
    \captionof{figure}{\textbf{EgoWearGen} generates egocentric videos for diverse wearable cameras from a single exocentric video. Given the exo input, it renders the views of six body-mounted cameras: the Aria head camera (Ego), a head camera with a randomly shifted and rotated mount (Head), a selfie camera facing the wearer, and cameras on the chest and both wrists. All views are generated with \textit{estimated} camera poses.}
    \label{fig:teaser}
\end{center}%
}]

\maketitle
{\let\thefootnote\relax\footnotetext{$^{*}$Work done during an internship at Meta.}}
\begin{abstract}
Egocentric video is valuable for training embodied agents, but collecting it at scale is expensive, and each recording is tied to a fixed camera placement. We present EgoWearGen, a framework that converts third-person videos into egocentric videos conditioned on explicit target camera poses, and we demonstrate it on six wearable camera placements across the head, face, chest, and wrists. We first estimate depth from the exocentric video and render the resulting point cloud from the target camera. This render provides camera motion and coarse scene layout, but under large viewpoint changes it is sparse and incomplete, weakening both scene content and camera control. To address both issues, we condition explicitly on Plücker embeddings of the target camera and introduce Cross-View Predictive Embedding (CVPE), which combines the exocentric video with the render to predict a dense semantic representation of the target view. By predicting features, not pixels, the model focuses on high-level content and layout and leaves ambiguous appearance to the generator. We inject this representation into a video diffusion model in a noise-dependent manner, guiding generation from global viewpoint and layout to local appearance and details. For in-the-wild videos without camera annotations, we further estimate the target camera trajectories from the exocentric video, extending the framework beyond calibrated datasets. Our method outperforms state-of-the-art baselines in video quality and camera accuracy. EgoWearGen opens a path to generating egocentric data for diverse wearable cameras from widely available third-person videos. 
\vspace{-5mm}
\end{abstract}    
\section{Introduction}

Large-scale egocentric video has driven advances in multimodal pretraining~\cite{lin2022egocentric, lyu2026reviv, li2025egom2p}, video understanding~\cite{goletto2024amego,plizzari2025osnom,han26singlelife}, and embodied policy learning~\cite{zheng2026egoscalescalingdexterousmanipulation, dyna2026dyna2, gr00tn1_2025}, showing hands and objects as the actor sees them. However, real-world collection is expensive, and each recording is tied to a specific camera placement.
Wearable devices and robots place cameras differently, on the head, face, chest, or wrist. These placements differ in field of view, occlusion, and motion, so every new placement requires a new collection.
Synthetic pipelines~\cite{li2024egogen} avoid physical capture, but their data alone is limited by 3D assets and the difficulty of generating realistic motion for detailed interactions.%

Third-person videos are far more abundant and cover a broad range of people, scenes, and activities~\cite{ kay2017kinetics,goyal2017something,miech2019howto100m}. Exo-to-ego generation has the potential to scale up egocentric data by turning these videos into first-person views for diverse wearable cameras. However, many existing methods rely on inputs rarely available in the wild, such as multiple synchronized exocentric views~\cite{NEURIPS2024_f5a8b5e5,mahdi2025exo2egosyn}, the first egocentric frame~\cite{ICLR2025_bf78fc72}, or manually annotated ego-camera poses and a pre-selected exo view with maximal ego overlap~\cite{Kang_2026_CVPR}.

Even when these inputs are available, existing methods struggle under the large viewpoint changes of wearable cameras. Following general camera-controllable video generation~\cite{yu2025trajectorycrafter,ren2025gen3c}, recent approaches~\cite{Kang_2026_CVPR,groundedexo2ego2026} lift the exocentric video to a point cloud and render it from the target camera as a geometric prior. This works for moderate viewpoint changes, but a wearable camera sees the scene up close and from angles that an exocentric camera meters away rarely observes. Much of the egocentric view is therefore unobserved, which causes two problems. First, the sparse render provides only a weak signal of camera motion. Second, the exocentric video indicates which objects are present but not where they appear in the egocentric view, and existing cues do not fill this gap: text prompts~\cite{Kang_2026_CVPR} lack spatial information, and object masks~\cite{groundedexo2ego2026} are reprojected from the first exocentric frame with the same depth as the render, so they are empty where the render is empty. As a result, generated videos often contain misplaced or hallucinated objects.

Although the appearance of unobserved regions is unpredictable, their semantics and layout can often be inferred. Inspired by V-JEPA~\cite{vjepa,mur2026v}, we predict them in feature space instead of pixel space. We introduce \textit{Cross-View Predictive Embedding (CVPE)}, which predicts dense DINO features~\cite{simeoni2025dinov3} of the target view from the exocentric video and the point cloud render. DINO features are more consistent across viewpoints than pixels, easing semantic transfer across views. To decouple camera control from the coverage of the render, we explicitly encode the target camera with Pl\"ucker embeddings~\cite{he2025cameractrl}. We inject the predicted features into a video diffusion model~\cite{wan2025} in a noise-dependent manner, so that layout and camera motion form at high noise levels and appearance is refined at low ones.

We demonstrate EgoWearGen on six camera placements that cover common wearable setups (\cref{fig:teaser}): smart glasses and loosely worn head cameras, selfie views, chest cameras, and wrist cameras. 
We train on Ego-Exo4D~\cite{grauman2024ego} together with synthetic videos rendered from virtual body-mounted cameras, which provide diverse camera conditions. Unlike EgoX~\cite{Kang_2026_CVPR}, which trains only on the best-overlapping exocentric view, we train on all exocentric views, as does the contemporaneous Ego-Forge~\cite{mahdi2026egoforge}, covering larger viewpoint changes.
When camera poses are not annotated, we estimate the ego-camera trajectory from the exocentric video with a learned regressor instead of manual annotation or pose-based heuristics, and attach the other cameras to the estimated body.
EgoWearGen outperforms EgoX~\cite{Kang_2026_CVPR} and Grounded-Exo2Ego~\cite{groundedexo2ego2026} on nearly all metrics, with about twice the object coverage of EgoX and 40\% lower camera rotation error than the best baseline. Our contributions are:

\begin{itemize}
    \item EgoWearGen, an exo-to-ego framework that conditions on explicit camera poses and generates egocentric videos for six wearable cameras.
    \item Cross-View Predictive Embedding, which predicts dense target-view features from the exocentric video and incomplete geometry to guide diffusion from coarse to fine.
    \item A learned estimator that recovers the metric ego-camera trajectory from the exo video, from which we derive all six camera trajectories for generation without GT poses.
\end{itemize}
\section{Related Work}

\subsection{Egocentric Data Capture}

While third-person video is available at web scale~\cite{caba2015activitynet, kay2017kinetics,goyal2017something,miech2019howto100m}, egocentric datasets~\cite{damen2018scaling, grauman2022ego4d, wang2023holoassist, 11094504, damen2022rescaling, NEURIPS2023_543d4e17} remain smaller, as such footage must be recorded by consenting capture-device wearers.
A separate line of work captures time-synchronized egocentric and exocentric views of the same activity~\cite{kwon2021h2o,sener2022assembly101, liu2024taco,grauman2024ego}, providing the cross-view correspondence that independently-collected datasets lack. 
The camera configurations in these captures are, however, limited: exocentric cameras sit at poses fixed by the capture rig, and the egocentric viewpoint is determined by the device's mounting configuration and the head motion recorded in each dataset. Synthetic datasets lift this limitation by rendering from exactly known, freely chosen cameras~\cite{ black2023bedlam,varol2017learning,akada2022unrealego}, which we exploit to relieve the camera-control constraint in exo-to-ego translation.

\subsection{Camera-controllable Video Generation}

As camera control is essential for applying video generators to content creation and simulation, many methods condition generation on a target trajectory, encoded as extrinsic matrices~\cite{wang2024motionctrl}, low-frequency RoPE bands~\cite{li26rerope} or Pl\"ucker ray maps~\cite{he2025cameractrl,xu2024camco,bahmani2025vd3d,he2025cameractrlii}. Later work refines how and when the camera condition is injected during denoising~\cite{bahmani2025ac3d,zhang2026dualcamctrl,liu2026tars,elkhalifi2026actcam}. These methods generate from text or a single image, mostly of static scenes~\cite{zhou2018stereo,ling2024dl3dv}, and move the camera gradually from the first frame. However, our target camera is meters away from the exocentric camera.

Other work re-renders an existing image or video from new viewpoints. Render-based methods lift the input to a point cloud and complete its render in the target view~\cite{yu2025viewcrafter,ren2025gen3c,yu2025trajectorycrafter,zhang2025recapture,lin2026vista4d}, some together with the source video~\cite{yu2025trajectorycrafter}, Pl\"ucker rays of the target camera~\cite{cao2025uni3c}, or both~\cite{lin2026vista4d}. Instead of rendering a point cloud, some methods condition directly on the source video, together with the target camera~\cite{vanhoorick2024gcd,bai2025recammaster} or with both cameras~\cite{huang2026spacetimepilot,xie2026lavr}. 
Both approaches have been extended to large viewpoint changes of up to 90$^\circ$~\cite{hu2025ex4d} or 180$^\circ$~\cite{vanhoorick2024gcd,cao2026freeorbit4d}, but the camera still starts at the source viewpoint and orbits the scene.
To select source content, prior methods use epipolar attention~\cite{xu2024camco}, geometry-aware attention~\cite{li2026cameraanything}, paired 3D point tracks~\cite{qiao2026track2view}, or retrieval of posed frames~\cite{fu2026plenopticdreamer,li2025vmem,sun2026worldplay,worldlabs2025rtfm}, and condition on features warped~\cite{chen2026semanticnvs} or rendered~\cite{kang2026geonvs,gu2026e3c} into the target view or extracted from video~\cite{dominici2026controldino}. 
These methods condition only on source content, used directly or transferred to the target view, while our method also predicts dense target-view features, including regions where nothing can be transferred.

As robotics increasingly learns from egocentric data~\cite{zheng2026egoscalescalingdexterousmanipulation,gr00tn1_2025}, egocentric generation, where the camera follows the trajectory of an agent or a wearer, has received growing attention. Existing methods drive the camera with an agent's navigation actions~\cite{bar2025nwm}, a wearer's body motion~\cite{bai2025peva,pallotta2026egocontrol,xiu2026egotwin,tu2026playerone}, or a wearer's head and hand motion~\cite{xie2026generatedreality,wang2026hand2world}. These methods aim to predict future frames from past egocentric frames or a single egocentric image. In contrast, our method generates egocentric videos for body-mounted cameras from a single third-person video.

\subsection{Exo-to-Ego Video Generation}

Early work synthesizes egocentric videos from exocentric views with GANs~\cite{liu2021cross}. Diffusion models were first applied at the image level, guided by a rasterized egocentric point cloud~\cite{cheng2024fourdiff} or by a projected point cloud, 3D hand poses, and text~\cite{park2026egoworld}. For videos, recent methods often require inputs that are rarely available in the wild. Exo2Ego-V~\cite{NEURIPS2024_f5a8b5e5} and Exo2EgoSyn~\cite{mahdi2025exo2egosyn} take four synchronized exocentric videos with known camera poses, and EgoExo-Gen~\cite{ICLR2025_bf78fc72} conditions on the first egocentric frame and predicts hand-object masks to guide generation. Syn2Seq-Forcing~\cite{mahdi2026synchrony} interpolates between exo and ego videos so that the view change becomes continuous, and WorldWander~\cite{song2026worldwander} translates between views through in-context learning without camera poses or depth, leaving the target viewpoint uncontrolled.

Closest to ours, EgoX~\cite{Kang_2026_CVPR}, Grounded-Exo2Ego~\cite{groundedexo2ego2026}, and Ego-Forge~\cite{mahdi2026egoforge} generate from a single exocentric video by reprojecting its estimated depth along the egocentric trajectory as a prior. EgoX keeps only static content in the render, Grounded-Exo2Ego adds object-level grounding with masks from the first exocentric frame, and Ego-Forge replaces the caption with conditioning tokens resampled from the model's hidden states. In all three, the sparse render is the main carrier of the target camera, so camera control weakens as the viewpoint change grows.
For in-the-wild videos, EgoX annotates the egocentric trajectory manually, Grounded-Exo2Ego derives it from estimated human and face poses and depth, and EgoExo-WM~\cite{tran2026egoexowm} places the camera at the eyes of an estimated body.
All of these works generate only a head-mounted view. In contrast, our method encodes the target camera explicitly, predicts dense target-view features where the render is incomplete, regresses the ego-camera trajectory directly from the exocentric video, and generates videos for six body-mounted cameras.

\section{Method}

Given an exo video and a target camera trajectory, CVPE predicts target-view features from the exo video and a point-cloud render (\cref{sec:cvpe}), and a diffusion model generates the target video conditioned on them (\cref{sec:wan}). Without annotated poses, we estimate the trajectory from the exo video (\cref{sec:tracking}). \cref{sec:syn} first describes our synthetic data.

\label{sec:method}

\begin{figure*}[t]
    \begin{center}
    \includegraphics[width=\textwidth]{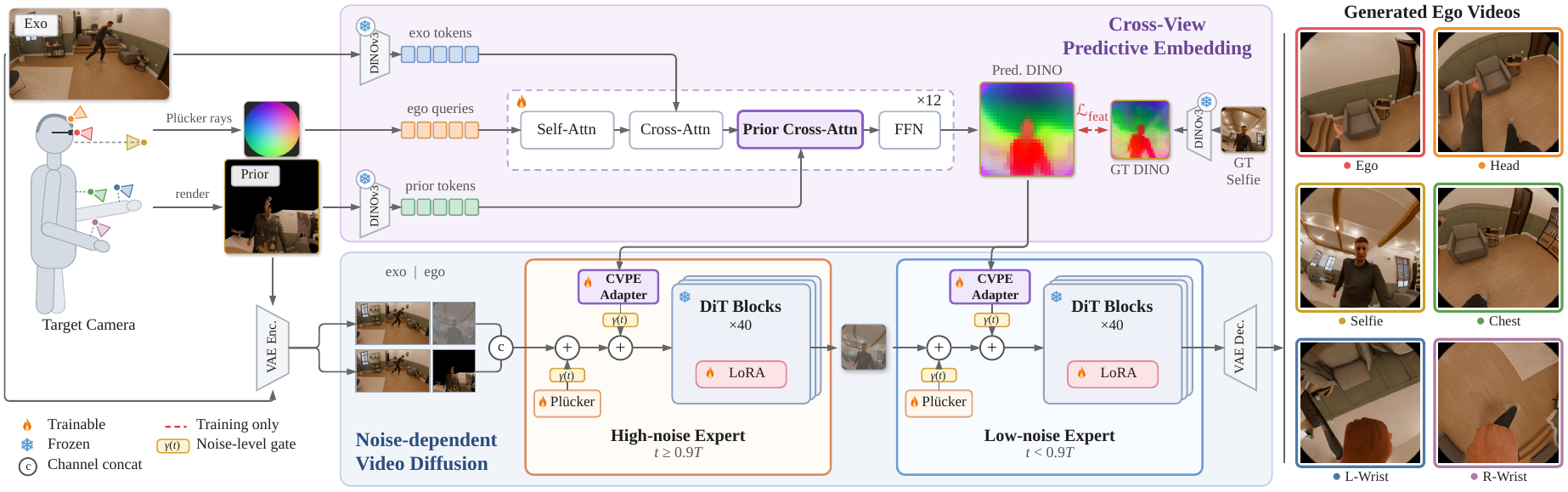}\vspace{-6mm}
    \end{center}
    \caption{\textbf{Overview.} Given an exo video and a target body-mounted camera, EgoWearGen first predicts what the target view should contain: the Cross-View Predictive Embedding (CVPE) infers target-view DINOv3 features from the exo video and a rendered prior (top, only one target view is visualized here). The ego video is then generated by a mixture-of-experts video diffusion model conditioned on these features and the Plücker embedding of the target camera (bottom), producing ego videos for all six mounts (right). The high-noise expert controls the camera viewpoint and scene layout at early denoising steps, and the low-noise expert refines details at later steps.\vspace{-5mm}
}    
    \label{fig:overview}
\end{figure*}

\subsection{Synthetic Data for Body-mounted Cameras}
\label{sec:syn}
Real exo--ego datasets~\cite{grauman2024ego} provide only one head-mounted RGB camera, on the Aria glasses~\cite{aria}. For other body-mounted viewpoints, we render a synthetic dataset in which every sequence is captured by four static exo cameras and multiple body-mounted cameras (\cref{fig:overview}, Target Camera). The target cameras share the Aria fisheye calibration and are rigidly attached to the body: the Aria head pose (Ego), the same pose with a random mounting perturbation (Head), a selfie camera facing the wearer (Selfie), and cameras on the chest and both wrists. The dataset contains 2{,}407 sequences, each with a unique motion and indoor environment from Nfinite~\cite{nfinite}, split into 2{,}287 training and 120 evaluation sequences. More details are in Supp. Mat. Sec. A.

\subsection{Cross-View Predictive Embedding}
\label{sec:cvpe}
The point-cloud render of the exo video (described below) is sparse and leaves regions unobserved by the exo camera empty, while a caption provides high-level semantic cues but does not specify the layout of the target view. We first predict dense DINOv3 features of the target view using a Cross-View Predictive Embedding (CVPE, Fig.~\ref{fig:overview} top). As in V-JEPA~\cite{vjepa,mur2026v}, the prediction is in a learned representation space. CVPE only has to determine what the target view contains and where, not its pixel-level appearance.

\noindent\textbf{Problem definition and notation.} Given an exo video $\mathbf{X}$ with camera $\pi^{\mathrm{exo}}$ and the point-cloud render $\mathbf{P}$ along the target camera trajectory $\pi^{\mathrm{ego}}$, where each camera consists of intrinsics and per-frame poses, the CVPE is a function
\begin{equation}
  f_{\theta}\!\left(
      E(\mathbf{X}),
      E(\mathbf{P}),
      \pi^{\mathrm{exo}},
      \pi^{\mathrm{ego}}
  \right)
  =
  \widehat{\mathbf{F}}^{\mathrm{ego}}
  \label{eq:cvpe}
\end{equation}
that predicts $\mathbf{F}^{\mathrm{ego}}=E(\mathbf{Y})$ of the target video $\mathbf{Y}$, where 
$E$ is the frozen DINOv3~\cite{simeoni2025dinov3} encoder applied to all three videos.
The features are predicted on the 13 frames temporally aligned with the video latents of the generator, on a 28$\times$28 grid.
We choose DINOv3 because its patch features are the most consistent across views among current foundation models~\cite{simeoni2025dinov3}, so exo features are informative about the target view, and the predicted features form a dense condition spatially aligned with the generator's tokens. %

\noindent\textbf{Dynamic point-cloud prior.} We obtain $\mathbf{P}$ by unprojecting the exo depth into a point cloud and rendering it from the target camera. Synthetic data use ground-truth depth, while real data combine two depth estimators. Per-frame metric depth~\cite{wang2026moge} has the correct scale but flickers over time, whereas video depth~\cite{chen2025video} is temporally consistent but lacks scale. We align the video depth to the metric depth with a per-frame scale and shift, fitted on static pixels and smoothed over time. Static points are averaged across frames to reduce noise, while dynamic points are kept per frame. The render contains moving people and objects, including the wearer's arms and hands. Finally, backface culling near the target camera keeps only surfaces facing it. 

\noindent\textbf{Cross-view decoder.} Exo and body-mounted views can differ drastically and share little visible area, leaving few direct pixel correspondences. We cast the prediction as a sequence-to-sequence problem and implement the CVPE as a transformer decoder. Every output token is a query for one patch of the target view. A query is defined only by the target camera $\pi^{\mathrm{ego}}$, through the Pl\"ucker embedding~\cite{he2025cameractrl} of its ray and a temporal embedding. Exo tokens are the exo features $E(\mathbf{X})$, embedded with the rays of $\pi^{\mathrm{exo}}$ in the same way. Both sets of rays are expressed in the frame of $\pi^{\mathrm{exo}}$, so the network can learn which exo patches are relevant to each target ray. In each block, the queries attend to each other across all frames and then to all exo tokens.

\noindent\textbf{Gated prior.} Although sparse, the render $\mathbf{P}$ provides geometrically grounded evidence of where scene content appears in the target view. We further condition the queries on its features $E(\mathbf{P})$ (prior tokens) to help the model generalize to unseen scenes. This is done by an additional cross-attention in each block, where each query attends only to the prior tokens of its own frame. The branch uses a zero-initialized projection~\cite{10377881} and a learned per-layer scalar gate, so the decoder starts exo-only and learns how much to trust the prior. CVPE is trained with $\mathcal{L}_{\mathrm{feat}}$, a channel-standardized smooth-$\ell_1$ loss between $\widehat{\mathbf{F}}^{\mathrm{ego}}$ and $\mathbf{F}^{\mathrm{ego}}$.

\subsection{Camera-Conditioned Video Diffusion}
\label{sec:wan}
Given the exo video $\mathbf{X}$, the render $\mathbf{P}$, the predicted features $\widehat{\mathbf{F}}^{\mathrm{ego}}$, the target camera $\pi^{\mathrm{ego}}$ and a caption $c$, the generator synthesizes the target video $\mathbf{Y}$ (\cref{fig:overview} bottom). The caption $c$ describes both views and is generated by \mbox{Qwen3-VL}~\cite{qwen3technicalreport}. Diffusion models form the layout at high noise levels and refine details at low ones~\cite{choi2022perception,balaji2022eDiff-I}. Under extreme viewpoint changes, these two stages face different problems: the layout must follow the target camera, while the details must be consistent with the exo view. We adopt a mixture-of-experts (MoE) diffusion transformer (DiT)~\cite{wan2025} with separate high-noise and low-noise experts. As in EgoX~\cite{Kang_2026_CVPR}, $\mathbf{X}$ and $\mathbf{Y}$ share one canvas on which only the ego half is noised, and the latent of $\mathbf{P}$ is concatenated to the ego half along the channel dimension. Unlike EgoX, we keep dynamic content in the render and additionally condition the DiT on the CVPE features and the target camera Pl\"ucker embedding.

\noindent\textbf{CVPE conditioning.} The CVPE predicts one feature map per latent frame, on the same spatial grid as the ego tokens, so each token can receive the prediction for its own patch directly, without learning the alignment through attention. An adapter $C$ with a zero-initialized output layer maps $\widehat{\mathbf{F}}^{\mathrm{ego}}$ to the DiT width, and its output is added to the ego tokens through a noise-level gate (\cref{eq:cond}).

\noindent\textbf{Camera conditioning.} The render and CVPE features encode the target camera only implicitly, and the render can be sparse or empty. We further condition explicitly on Pl\"ucker ray maps $\mathbf{R}^{\mathrm{exo}}$ and $\mathbf{R}^{\mathrm{ego}}$ computed from $\pi^{\mathrm{exo}}$ and $\pi^{\mathrm{ego}}$, expressed in the exo camera frame as in \cref{sec:cvpe} (which also enables free camera moves, see Supp.\ Mat.\ Sec.~E.5). A pretrained camera adapter $A$~\cite{wan22funa14bcontrolcamera} with a separate LoRA~\cite{hu2022lora} for each view maps each ray map to the DiT token grid, and its output is likewise added through the noise-level gate.

\noindent\textbf{Noise-level gate.} The conditions need not contribute equally throughout sampling (\eg, the target camera matters most while the layout is formed). The backbone already modulates every block with the timestep $t$ through adaLN, but a condition added to the input tokens enters with the same strength at every noise level, and the network would have to suppress it internally wherever it is not useful. We instead scale each condition by a gate that depends on $t$. With $\mathbf{h}^{v}$ the input tokens of view $v \in \{\mathrm{exo}, \mathrm{ego}\}$, we add
{\setlength{\abovedisplayskip}{3pt}\setlength{\belowdisplayskip}{3pt}\setlength{\jot}{2pt}%
\begin{equation}
\begin{aligned}
  \mathbf{h}^{\mathrm{ego}} &\leftarrow \mathbf{h}^{\mathrm{ego}} + \big(1 + \gamma^{F}(t)\big) \odot C(\widehat{\mathbf{F}}^{\mathrm{ego}}), \\
  \mathbf{h}^{v} &\leftarrow \mathbf{h}^{v} + \big(\mathbf{g}^{v} + \gamma^{v}(t)\big) \odot A(\mathbf{R}^{v}).
\end{aligned}
\label{eq:cond}
\end{equation}}%
The offsets $\gamma^{F}, \gamma^{\mathrm{exo}}, \gamma^{\mathrm{ego}}$ are predicted from the timestep embedding by an MLP.
Its output layer, the per-channel gates $\mathbf{g}^{v}$, and the output layer of $C$ are initialized to zero.

\noindent\textbf{Training.} We first train CVPE with $\mathcal{L}_{\mathrm{feat}}$, then freeze it and train the generator on its predictions $\widehat{\mathbf{F}}^{\mathrm{ego}}$. Both experts are initialized from Wan2.2-I2V-A14B~\cite{wan2025} and trained independently on their own noise bands. 
With $\mathbf{z}_0$ the ego latent, $\boldsymbol{\epsilon}\sim\mathcal{N}(\mathbf{0},\mathbf{I})$, $\mathbf{z}_t=(1-\sigma_t)\mathbf{z}_0+\sigma_t\boldsymbol{\epsilon}$ with noise level $\sigma_t$, and $\mathcal{S}=\{\mathbf{X},\mathbf{P},\widehat{\mathbf{F}}^{\text{ego}},\pi^{\text{exo}},\pi^{\text{ego}},c\}$ the conditions, each expert $v_\theta$ minimizes the rectified-flow loss on the ego tokens:
\begin{equation}
  \mathcal{L}_{\mathrm{diff}} = \mathbb{E}_{t,\boldsymbol{\epsilon}}\big[\, w(t)\,
  \| v_{\theta}(\mathbf{z}_t, t, \mathcal{S}) - (\boldsymbol{\epsilon} - \mathbf{z}_0) \|_2^2 \big],
  \label{eq:diff}
\end{equation}
where $w(t)$ is a timestep weight. The backbone is frozen and we train rank-32 LoRA on all DiT blocks together with $C$, the LoRA of $A$, and the gates. The caption, render, and CVPE features are each replaced with a null input with probability $0.05$, and all three jointly with probability $0.05$.

\subsection{Egocentric Camera Tracking from Exo-Video}
\label{sec:tracking}
EgoX~\cite{Kang_2026_CVPR} annotates the ego-trajectory manually for in-the-wild videos, and others~\cite{tran2026egoexowm,groundedexo2ego2026} derive it from an estimated human body. 
We instead learn to estimate it from the exo video $\mathbf{X}$. We predict the per-frame 6-DoF pose $(\mathbf{R}_t, \mathbf{t}_t)$ of the head-mounted camera in the exo camera frame.

\noindent\textbf{Architecture.} For each frame, the model combines three cues about the camera wearer. \emph{Body:} the temporal transformer of PromptHMR (pHMR)~\cite{wang2025prompthmr} takes per-frame body tokens and 2D keypoints as input. We use its output features and the metric head position and rotation of the \mbox{SMPL-X}~\cite{SMPL-X:2019} body it estimates.
\emph{Head appearance:} the body estimate gives only a coarse head orientation, so we crop the head, encode it with a \mbox{DINOv2} ViT-S~\cite{oquab2024dinov}, and add an embedding of the crop location and size. \emph{Scene:} the frozen CLS token of the pHMR image encoder, a \mbox{DINOv2} ViT-L, provides global context. The concatenated per-frame features pass through a new two-layer temporal transformer, which predicts per-frame camera poses. We fine-tune the pHMR transformer and the last six blocks of the ViT-S.

\noindent\textbf{Pose parameterization.} Instead of directly regressing 3D translation, we predict the image location
  $(u_t,v_t)$ of the ego-camera center relative to the head crop and its depth $z_t$. The translation is recovered by back-projecting this prediction as
  $\mathbf{t}_t=z_t\mathbf{K}^{-1}\left[u_t,v_t,1\right]^\top$, with $\mathbf{K}$ the exo camera intrinsics. For depth, pHMR~\cite{wang2025prompthmr} provides a fixed initial estimate $r$, defined
  as the clip-mean log head depth. We predict one global depth residual $a$ for the entire clip and one per-frame residual $m_t$: $\log z_t=r+a+m_t$. The per-frame residuals $m_t$ are defined to have zero mean over the clip, \ie, $a$ adjusts the overall depth, while $m_t$ describes only
  frame-to-frame depth changes. For rotation, the head crop discards absolute image location. We restore it through the viewing ray defined by $(u_t,v_t)$ and predict rotation
  relative to this ray: $\mathbf{R}_t=\mathbf{R}_{\mathrm{ray}}(u_t,v_t)\mathbf{R}^{\mathrm{rel}}_t$. During training, we decode the predictions into 6-DoF poses and minimize a Huber translation loss and a geodesic rotation loss against the
  ground-truth Ego-Exo4D egocentric camera trajectory~\cite{grauman2024ego}.

 \noindent\textbf{Other body-mounted cameras.} We decode the pHMR pose into global bone transforms using the body model's kinematic chain. After aligning the head transform with the estimated ego-camera trajectory, we compose each target-bone transform with its fixed camera-mount transform to obtain the corresponding body-mounted camera trajectory.
\section{Experiments}

\noindent\textbf{Implementation details.} We train on 518K 49-frame exo--target pairs: 347K real pairs from the official Ego-Exo4D~\cite{grauman2024ego} training split, the same split used by the baselines, with the head-mounted RGB camera as target, and 171K synthetic pairs with four exo and multiple body-mounted cameras. Both stages use AdamW with a batch size of 128. The CVPE (12 blocks, width 1024) is trained at a learning rate of $2{\times}10^{-4}$ on 64 A100 GPUs for 7K iterations (4 hours). Each DiT expert is trained at a learning rate of $10^{-4}$ on 128 A100 GPUs for 9K iterations (3.5 days). The two experts are trained in parallel. At inference, we use 50 sampling steps and a classifier-free guidance scale of 5.0 on the text. Further details are in Supp. Mat. Sec. B.

\subsection{Comparison on Real-World Videos}

\begin{table*}[t]
\centering
\small
\caption{\textbf{Quantitative comparison on Ego-Exo4D.}  All methods use the same Seen (387 clips) and Unseen (100 clips) splits. $\Delta$ denotes the mean per-video absolute deviation from the paired GT VBench~\cite{huang2023vbench} score. Camera errors are means after filtering ViPE~\cite{huang2025vipe} failures. \vspace{-3mm}}
\label{tab:controlled_eval487_ours9k}
\resizebox{\textwidth}{!}{%
\begin{tabular}{cc cccc cccc cccc cccc}
\toprule
\multirow[c]{2}{*}{Split} & \multirow[c]{2}{*}{Method} & \multicolumn{4}{c}{Image} & \multicolumn{4}{c}{Coverage-adjusted Object} & \multicolumn{4}{c}{Video} & \multicolumn{4}{c}{Camera} \\
\cmidrule(lr){3-6}\cmidrule(lr){7-10}\cmidrule(lr){11-14}\cmidrule(lr){15-18}
& & PSNR$\uparrow$ & SSIM$\uparrow$ & LPIPS$\downarrow$ & CLIP-I$\uparrow$ & LocScore$_c\uparrow$ & IoU$_c\uparrow$ & Contour$_c\uparrow$ & MatchCov$\uparrow$ & FVD$\downarrow$ & $\Delta$Flick$\downarrow$ & $\Delta$Smooth$\downarrow$ & $\Delta$Dyn$\downarrow$ & RotErr ($^\circ$)$\downarrow$ & TransErr$\downarrow$ & CamMC$\downarrow$ & ATE$\downarrow$ \\
\midrule
\multirow[c]{3}{*}{Seen Scenes} & EgoX~\cite{Kang_2026_CVPR} & 14.938 & 0.5331 & 0.4711 & 0.8971 & 0.3783 & 0.2193 & 0.1876 & 0.3953 & 241.5 & 0.00624 & 0.00250 & 0.02842 & 6.531 & 0.2131 & 0.2818 & 0.2593 \\
 & Grounded-Exo2Ego~\cite{groundedexo2ego2026} & 18.727 & 0.6128 & 0.3440 & 0.8963 & 0.2374 & 0.1862 & 0.1724 & 0.2429 & 141.7 & 0.00338 & 0.00212 & \textbf{0.01292} & 6.184 & 0.1891 & 0.2598 & 0.2368 \\
 & Ours & \textbf{19.654} & \textbf{0.6597} & \textbf{0.2488} & \textbf{0.9369} & \textbf{0.7393} & \textbf{0.5671} & \textbf{0.5194} & \textbf{0.7519} & \textbf{112.2} & \textbf{0.00277} & \textbf{0.00116} & 0.01550 & \textbf{3.560} & \textbf{0.1368} & \textbf{0.1698} & \textbf{0.1747} \\
\midrule
\multirow[c]{3}{*}{Unseen Scenes} & EgoX~\cite{Kang_2026_CVPR} & 13.267 & 0.4248 & 0.5347 & 0.8812 & 0.1435 & 0.0626 & 0.0515 & 0.1500 & 733.3 & 0.00561 & 0.00255 & 0.08000 & 3.889 & 0.1919 & 0.2493 & 0.2282 \\
 & Grounded-Exo2Ego~\cite{groundedexo2ego2026} & \textbf{16.114} & 0.5006 & 0.4575 & 0.8781 & 0.0197 & 0.0151 & 0.0144 & 0.0200 & 535.9 & 0.00439 & 0.00161 & \textbf{0.02000} & 2.991 & 0.1945 & 0.2306 & 0.2322 \\
 & Ours & 15.795 & \textbf{0.5084} & \textbf{0.4123} & \textbf{0.9101} & \textbf{0.2966} & \textbf{0.1952} & \textbf{0.1690} & \textbf{0.3100} & \textbf{503.9} & \textbf{0.00331} & \textbf{0.00107} & 0.05000 & \textbf{1.790} & \textbf{0.1516} & \textbf{0.1711} & \textbf{0.1758} \\
\bottomrule
\end{tabular}%
}
\vspace{-3mm}
\end{table*}

\begin{figure*}[t]
  \centering
  \includegraphics[width=\textwidth]{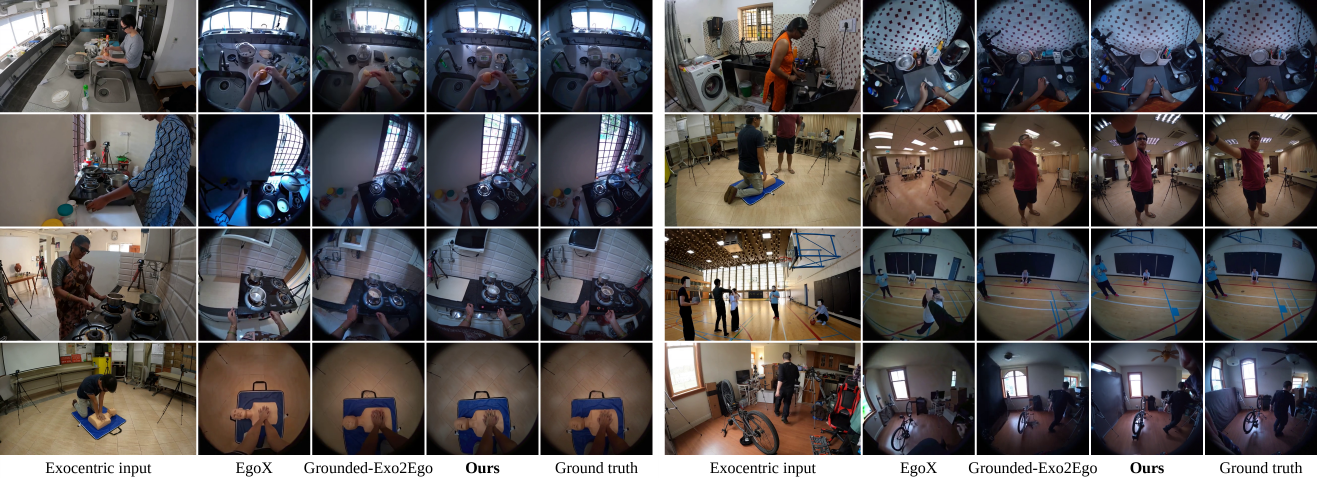}\vspace{-3mm}
  \caption{\textbf{Qualitative comparison on Ego-Exo4D} (\cref{tab:controlled_eval487_ours9k}). We show sequences from the Grounded-Exo2Ego project page and run EgoX with its released model. Each row shows one frame of a different sequence. EgoX often renders a wrong viewpoint (left, rows 2--3; right, row 1), misses people clearly visible in the exocentric view (right, row 4), and hallucinates people (right, row 3). Grounded-Exo2Ego keeps the viewpoint closer to the ground truth but renders objects with the wrong appearance, \eg, the rice cooker (left, row 1) and the items on the counter (right, row 1), misses the front wheel of the bike and the ceiling fan (right, row 4), and distorts the mannequin and blurs the hands (left, row 4). Ours recovers both the viewpoint and the objects more faithfully. See more results in the supplementary video.\vspace{-5mm}}
  \label{fig:qual}
\end{figure*}

\noindent\textbf{Benchmark and baselines.}
We follow the benchmark of EgoX~\cite{Kang_2026_CVPR}, which contains 387 Seen and 100 Unseen Ego-Exo4D~\cite{grauman2024ego} clips of 49 frames at $448{\times}448$.
The Seen clips come from official training takes, most of which EgoX also trains on, while the Unseen clips and the test sets of \cref{tab:aria400_all} come from official test takes not used for training.
We compare with EgoX and Grounded-Exo2Ego~\cite{groundedexo2ego2026} on these clips.
Because EgoX does not release its evaluation code, we generate its outputs with the released model and score all three methods with the same evaluator, so our EgoX numbers differ from those reported in~\cite{Kang_2026_CVPR}.
The Grounded-Exo2Ego authors ran this evaluator on their own outputs.
We report image quality, object consistency, video quality, and camera motion, and describe metric details in Supp. Mat. Sec. C.

\noindent\textbf{Results.}
EgoWearGen achieves the best result on nearly all metrics in \cref{tab:controlled_eval487_ours9k}, with the largest margin for object consistency and camera motion.
\cref{fig:qual} shows where the baselines go wrong.
EgoX lacks an explicit camera embedding and often generates a wrong viewpoint, especially when the render is sparse.
Grounded-Exo2Ego usually gets the viewpoint right, but objects change appearance or disappear.
In EgoWearGen, the Pl\"ucker embedding specifies the target camera directly, and the CVPE predicts what the target view contains, including regions where the render is empty.

\noindent\textbf{PSNR \vs content fidelity.} Grounded-Exo2Ego has a slightly higher PSNR on Unseen scenes (16.1 \vs 15.8\,dB). PSNR is derived from the $\ell_2$ error, and blurring causes only a small $\ell_2$ change despite a large perceptual one~\cite{zhang2018unreasonable}. For example, Grounded-Exo2Ego renders the mannequin's face and hands in \cref{fig:qual} (left, last row) as blurry shapes, yet its PSNR on this frame is close to ours. EgoWearGen leads on LPIPS, CLIP-I, all object scores, and FVD on both splits. On Unseen scenes, its MatchCov, the fraction of clips with at least one object matched to the ground truth, is twice that of EgoX and over ten times that of Grounded-Exo2Ego.

\subsection{Comparison on Diverse Camera Placements}

\begin{table*}[t]
\centering
\small
\caption{\textbf{Comparison on diverse camera placements.} We evaluate 266 scene- and sequence-disjoint synthetic exo–ego pairs with matched inputs, following the protocol of Tab.~\ref{tab:controlled_eval487_ours9k}. Ego + Head combines standard and offset mounts, and Wrist pools both hands. Our method leads on all 16 metrics overall. EgoX matches no object at the 0.9 similarity threshold (Supp. Mat. Sec. C), so its object scores are zero. FVD is reported only for Overall, and camera errors use 246 jointly valid clips. Grounded-Exo2Ego~\cite{groundedexo2ego2026} is not included as its code is not public.\vspace{-3mm}}
\label{tab:synthetic266_grouped_cameras}
\resizebox{\textwidth}{!}{%
\begin{tabular}{cc cccc cccc cccc cccc}
\toprule
\multirow[c]{2}{*}{Placement} & \multirow[c]{2}{*}{Method} & \multicolumn{4}{c}{Image} & \multicolumn{4}{c}{Coverage-adjusted Object} & \multicolumn{4}{c}{Video} & \multicolumn{4}{c}{Camera} \\
\cmidrule(lr){3-6}\cmidrule(lr){7-10}\cmidrule(lr){11-14}\cmidrule(lr){15-18}
& & PSNR$\uparrow$ & SSIM$\uparrow$ & LPIPS$\downarrow$ & CLIP-I$\uparrow$ & LocScore$_c\uparrow$ & IoU$_c\uparrow$ & Contour$_c\uparrow$ & MatchCov$\uparrow$ & FVD$\downarrow$ & $\Delta$Flick$\downarrow$ & $\Delta$Smooth$\downarrow$ & $\Delta$Dyn$\downarrow$ & RotErr ($^\circ$)$\downarrow$ & TransErr$\downarrow$ & CamMC$\downarrow$ & ATE$\downarrow$ \\
\midrule
\multirow[c]{2}{*}{\shortstack[c]{Ego + Head\\(88)}} & EgoX & 8.752 & 0.3672 & 0.7509 & 0.7607 & 0.0000 & 0.0000 & 0.0000 & 0.0000 & -- & 0.01251 & 0.00586 & \textbf{0.00000} & 14.761 & 0.3094 & 0.4979 & 0.3515 \\
 & Ours & \textbf{18.052} & \textbf{0.6554} & \textbf{0.3662} & \textbf{0.9308} & \textbf{0.5507} & \textbf{0.4579} & \textbf{0.4286} & \textbf{0.5568} & -- & \textbf{0.00451} & \textbf{0.00212} & \textbf{0.00000} & \textbf{3.703} & \textbf{0.0950} & \textbf{0.1395} & \textbf{0.1117} \\
\midrule
\multirow[c]{2}{*}{\shortstack[c]{Selfie\\(44)}} & EgoX & 8.280 & 0.3273 & 0.7605 & 0.7206 & 0.0000 & 0.0000 & 0.0000 & 0.0000 & -- & 0.01677 & 0.00864 & 0.02273 & 12.813 & 0.3648 & 0.4963 & 0.4189 \\
 & Ours & \textbf{18.346} & \textbf{0.6383} & \textbf{0.3296} & \textbf{0.8884} & \textbf{0.6766} & \textbf{0.6308} & \textbf{0.5814} & \textbf{0.6818} & -- & \textbf{0.00409} & \textbf{0.00283} & \textbf{0.00000} & \textbf{4.234} & \textbf{0.1604} & \textbf{0.2012} & \textbf{0.1907} \\
\midrule
\multirow[c]{2}{*}{\shortstack[c]{Chest\\(44)}} & EgoX & 8.964 & 0.3308 & 0.7719 & 0.7497 & 0.0000 & 0.0000 & 0.0000 & 0.0000 & -- & 0.02194 & 0.01125 & \textbf{0.00000} & 12.699 & 0.9751 & 1.1072 & 1.1203 \\
 & Ours & \textbf{17.812} & \textbf{0.6190} & \textbf{0.3566} & \textbf{0.9207} & \textbf{0.5625} & \textbf{0.5073} & \textbf{0.4866} & \textbf{0.5682} & -- & \textbf{0.00673} & \textbf{0.00411} & \textbf{0.00000} & \textbf{4.090} & \textbf{0.7929} & \textbf{0.8270} & \textbf{0.9113} \\
\midrule
\multirow[c]{2}{*}{\shortstack[c]{Wrist\\(90)}} & EgoX & 7.968 & 0.3254 & 0.8311 & 0.7262 & 0.0000 & 0.0000 & 0.0000 & 0.0000 & -- & 0.02169 & 0.01340 & 0.01111 & 45.444 & 0.8438 & 1.4010 & 0.9985 \\
 & Ours & \textbf{17.955} & \textbf{0.6431} & \textbf{0.3620} & \textbf{0.9089} & \textbf{0.2301} & \textbf{0.2007} & \textbf{0.1389} & \textbf{0.2333} & -- & \textbf{0.00657} & \textbf{0.00469} & \textbf{0.00000} & \textbf{24.166} & \textbf{0.5570} & \textbf{0.8200} & \textbf{0.6829} \\
\midrule
\multirow[c]{2}{*}{\shortstack[c]{Overall\\(266)}} & EgoX & 8.444 & 0.3404 & 0.7831 & 0.7406 & 0.0000 & 0.0000 & 0.0000 & 0.0000 & 1014.7 & 0.01788 & 0.00976 & 0.00752 & 23.814 & 0.5968 & 0.8831 & 0.6934 \\
 & Ours & \textbf{18.028} & \textbf{0.6424} & \textbf{0.3571} & \textbf{0.9147} & \textbf{0.4650} & \textbf{0.4077} & \textbf{0.3654} & \textbf{0.4699} & \textbf{143.4} & \textbf{0.00550} & \textbf{0.00344} & \textbf{0.00000} & \textbf{10.347} & \textbf{0.3664} & \textbf{0.4778} & \textbf{0.4366} \\
\bottomrule
\end{tabular}%
}
\vspace{-3mm}
\end{table*}

\begin{table*}[t]
\centering
\small
\caption{\textbf{Generalization across real camera placements.} We evaluate 400 official-test Ego-Exo4D clips, each paired with RGB, \mbox{SLAM-L}, and SLAM-R targets, using matched inputs. Neither method is trained on SLAM videos. SLAM predictions are scored in grayscale. ``All cameras'' pools all 1,200 targets. Camera errors are means on a common ViPE-valid subset.\vspace{-3mm}}
\label{tab:aria400_all}
\resizebox{\textwidth}{!}{%
\begin{tabular}{cc cccc cccc cccc cccc}
\toprule
Camera & Method & \multicolumn{4}{c}{Image} & \multicolumn{4}{c}{Coverage-adjusted Object} & \multicolumn{4}{c}{Video} & \multicolumn{4}{c}{Camera} \\
\cmidrule(lr){3-6}\cmidrule(lr){7-10}\cmidrule(lr){11-14}\cmidrule(lr){15-18}
& & PSNR$\uparrow$ & SSIM$\uparrow$ & LPIPS$\downarrow$ & CLIP-I$\uparrow$ & LocScore$_c\uparrow$ & IoU$_c\uparrow$ & Contour$_c\uparrow$ & MatchCov$\uparrow$ & FVD$\downarrow$ & $\Delta$Flick$\downarrow$ & $\Delta$Smooth$\downarrow$ & $\Delta$Dyn$\downarrow$ & RotErr ($^\circ$)$\downarrow$ & TransErr$\downarrow$ & CamMC$\downarrow$ & ATE$\downarrow$ \\
\midrule
\multirow[c]{2}{*}{RGB} & EgoX~\cite{Kang_2026_CVPR} & 13.084 & 0.4415 & 0.5399 & 0.8716 & 0.1129 & 0.0501 & 0.0378 & 0.1225 & 313.5 & 0.00861 & 0.00346 & 0.09750 & 5.130 & 0.1772 & 0.2456 & 0.2036 \\
 & Ours & \textbf{16.783} & \textbf{0.5523} & \textbf{0.3825} & \textbf{0.9086} & \textbf{0.4565} & \textbf{0.3129} & \textbf{0.2557} & \textbf{0.4675} & \textbf{180.4} & \textbf{0.00345} & \textbf{0.00145} & \textbf{0.06000} & \textbf{2.092} & \textbf{0.0975} & \textbf{0.1219} & \textbf{0.1136} \\
\midrule
\multirow[c]{2}{*}{SLAM-L} & EgoX~\cite{Kang_2026_CVPR} & 11.228 & 0.3841 & 0.5681 & 0.8567 & 0.0819 & 0.0119 & 0.0082 & 0.0925 & 478.1 & \textbf{0.01055} & 0.00542 & 0.07250 & 6.213 & 0.1745 & 0.2590 & \textbf{0.2020} \\
 & Ours & \textbf{13.017} & \textbf{0.4744} & \textbf{0.4650} & \textbf{0.8731} & \textbf{0.1541} & \textbf{0.0637} & \textbf{0.0510} & \textbf{0.1625} & \textbf{374.3} & 0.01067 & \textbf{0.00495} & \textbf{0.04250} & \textbf{3.928} & \textbf{0.1721} & \textbf{0.2199} & 0.2072 \\
\midrule
\multirow[c]{2}{*}{SLAM-R} & EgoX~\cite{Kang_2026_CVPR} & 10.580 & 0.3702 & 0.5840 & 0.8552 & 0.0501 & 0.0077 & 0.0042 & 0.0600 & 446.6 & 0.01055 & \textbf{0.00510} & 0.08250 & 5.979 & 0.1234 & 0.2091 & 0.1402 \\
 & Ours & \textbf{12.068} & \textbf{0.4474} & \textbf{0.4997} & \textbf{0.8713} & \textbf{0.1256} & \textbf{0.0512} & \textbf{0.0434} & \textbf{0.1350} & \textbf{319.3} & \textbf{0.01028} & \textbf{0.00510} & \textbf{0.05000} & \textbf{3.131} & \textbf{0.0815} & \textbf{0.1236} & \textbf{0.0948} \\
\midrule
\multirow[c]{2}{*}{All cameras} & EgoX~\cite{Kang_2026_CVPR} & 11.631 & 0.3986 & 0.5640 & 0.8612 & 0.0816 & 0.0232 & 0.0167 & 0.0917 & 271.7 & 0.00990 & 0.00466 & 0.08417 & 5.775 & 0.1585 & 0.2380 & 0.1820 \\
 & Ours & \textbf{13.956} & \textbf{0.4913} & \textbf{0.4491} & \textbf{0.8844} & \textbf{0.2454} & \textbf{0.1426} & \textbf{0.1167} & \textbf{0.2550} & \textbf{175.9} & \textbf{0.00813} & \textbf{0.00383} & \textbf{0.05083} & \textbf{3.052} & \textbf{0.1172} & \textbf{0.1553} & \textbf{0.1387} \\
\bottomrule
\end{tabular}%
}
\vspace{-5mm}
\end{table*}

\begin{table}[t]
\centering
\scriptsize
\caption{Ego trajectory estimation on the Ego-Exo4D test split. Pos., Ctr.\ (error after removing each clip's mean offset), ATE, and RPE-T are in cm; ARE and RPE-R are in degrees.\vspace{-3mm}}
\label{tab:ego_traj}
\resizebox{\columnwidth}{!}{%
\begin{tabular}{lcccccc}
\toprule
Method & Pos.$\downarrow$ & Ctr.$\downarrow$ & ATE$\downarrow$ & ARE$\downarrow$ & RPE-T$\downarrow$ & RPE-R$\downarrow$ \\
\midrule
PromptHMR left eye & 32.73 & 5.94 & 47.72 & 22.24 & 1.393 & 1.398 \\
Direct regression & 14.41 & 3.27 & 26.12 & 12.87 & 0.552 & 0.946 \\
\quad + scene & 13.17 & 3.20 & 24.58 & 12.59 & 0.543 & 0.931 \\
\quad + head pose & 12.48 & 3.18 & 23.23 & 12.04 & 0.530 & 0.928 \\
\midrule
Ours & \textbf{9.71} & \textbf{2.32} & \textbf{21.69} & \textbf{9.06} & \textbf{0.439} & \textbf{0.795} \\
\bottomrule
\end{tabular}}
\vspace{-6mm}
\end{table}

\noindent\textbf{Synthetic placements.}
\cref{tab:synthetic266_grouped_cameras} evaluates the six body-mounted cameras on 266 synthetic pairs from sequences and scenes not used for training.
EgoX is evaluated zero-shot, while ours is trained on real and synthetic data.
In the qualitative results in Supp. Mat. Sec. E.1, EgoX often produces dark frames, and for most mounts its output resembles a head-mounted view.
EgoWearGen follows each target camera and recovers the wearer's hand in the wrist views.
The wrist cameras are the most difficult placements. They rotate quickly with the hand and often view the scene tilted or upside down. The hand also covers much of the frame, while it is only a small region in the exo video.

\begin{figure*}[t]
\centering
\includegraphics[width=\textwidth]{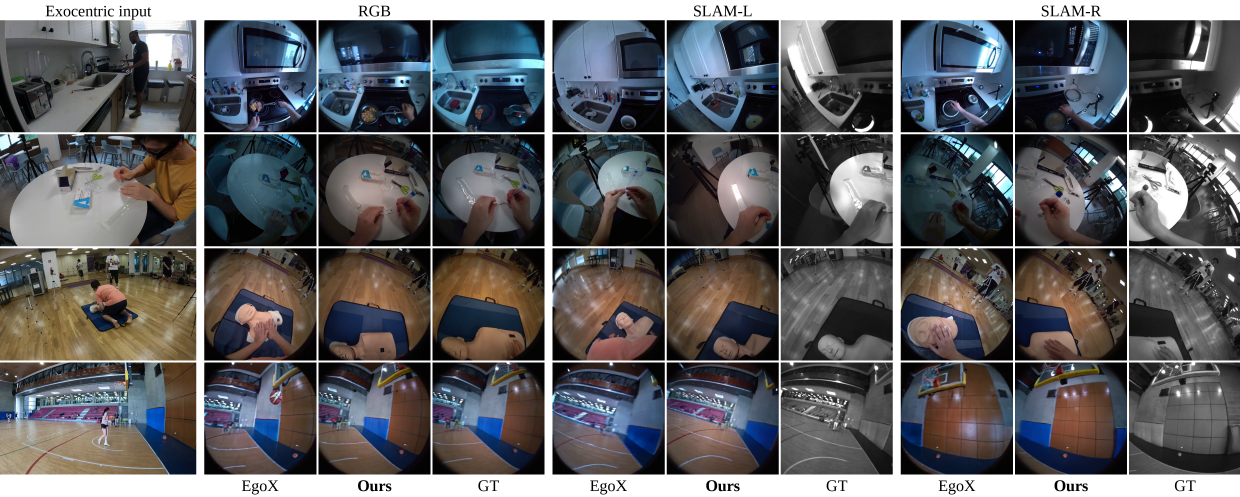}\vspace{-3mm}
\caption{\textbf{Qualitative comparison on Aria RGB and unseen SLAM cameras from the Ego-Exo4D official test split} (\cref{tab:aria400_all}). Each row shows one exocentric input and the egocentric frames generated by EgoX~\cite{Kang_2026_CVPR} and our method for the Aria RGB, SLAM-left, and SLAM-right cameras, together with the ground truth. Both methods receive the same exocentric video, geometric prior render, caption, and target camera. Predictions are shown in color as generated, while the SLAM ground truth is the native grayscale recording.\vspace{-3mm}}
\label{fig:qual_aria}
\end{figure*}

\noindent\textbf{Unseen real cameras.} We evaluate on the two mono-chrome SLAM cameras of the Aria glasses in \cref{tab:aria400_all}.
Their intrinsics and extrinsics both differ from the RGB camera, and neither method is trained on them. We score all SLAM-camera predictions in grayscale.
EgoWearGen improves all image and object metrics and FVD on both SLAM cameras and has a much lower rotation error than EgoX.
Even on these unseen cameras, our LPIPS and object coverage are better than those of EgoX on the RGB camera it is trained for.
In \cref{fig:qual_aria}, EgoX often renders a wrong viewpoint, while ours stays closer to the ground truth on all three cameras.

\begin{table*}[t]
\centering
\small
\caption{\textbf{Ablation studies} on 400 clips randomly selected from the official Ego-Exo4D test split. We compare the full model with DiTs retrained without CVPE features (\textit{w/o CVPE}) or without synthetic data (\textit{w/o syn.}), and with the full model after nulling at test time either its DiT render input (\textit{Null render}) or its CVPE features (\textit{Null CVPE}). Camera errors are computed on clips valid for all variants. Best results are in \textbf{bold}, and second-best results are \underline{underlined}.\vspace{-3mm}}
\label{tab:ablation}
\resizebox{\textwidth}{!}{%
\begin{tabular}{l cccc cccc cccc cccc}
\toprule
\multirow[c]{2}{*}{Method} & \multicolumn{4}{c}{Image} & \multicolumn{4}{c}{Coverage-adjusted Object} & \multicolumn{4}{c}{Video} & \multicolumn{4}{c}{Camera} \\
\cmidrule(lr){2-5}\cmidrule(lr){6-9}\cmidrule(lr){10-13}\cmidrule(lr){14-17}
& PSNR$\uparrow$ & SSIM$\uparrow$ & LPIPS$\downarrow$ & CLIP-I$\uparrow$ & LocScore$_c\uparrow$ & IoU$_c\uparrow$ & Contour$_c\uparrow$ & MatchCov$\uparrow$ & FVD$\downarrow$ & $\Delta$Flick$\downarrow$ & $\Delta$Smooth$\downarrow$ & $\Delta$Dyn$\downarrow$ & RotErr ($^\circ$)$\downarrow$ & TransErr$\downarrow$ & CamMC$\downarrow$ & ATE$\downarrow$ \\
\midrule
\textit{Full} & \underline{16.783} & \underline{0.5523} & 0.3825 & \underline{0.9086} & 0.4565 & \underline{0.3129} & \underline{0.2557} & 0.4675 & \underline{180.4} & \textbf{0.00345} & \textbf{0.00145} & \underline{0.06000} & \underline{1.940} & \textbf{0.0939} & \textbf{0.1166} & \textbf{0.1093} \\
\midrule
\textit{w/o CVPE} (retrained) & 16.555 & 0.5487 & \underline{0.3805} & 0.9085 & 0.4177 & 0.2866 & 0.2429 & 0.4300 & 187.2 & 0.00411 & \underline{0.00153} & \textbf{0.05750} & \textbf{1.542} & 0.1194 & \underline{0.1350} & 0.1391 \\
\textit{w/o syn.} (retrained) & \textbf{17.154} & \textbf{0.5665} & \textbf{0.3680} & \textbf{0.9104} & \textbf{0.4929} & \textbf{0.3311} & \textbf{0.2730} & \textbf{0.5050} & \textbf{169.0} & \underline{0.00375} & 0.00159 & 0.06500 & 2.135 & 0.1264 & 0.1519 & 0.1467 \\
\hdashline
\textit{Null render} & 16.681 & 0.5492 & 0.3903 & 0.9082 & \underline{0.4567} & 0.2961 & 0.2402 & \underline{0.4700} & 185.2 & 0.00376 & 0.00198 & 0.07750 & 3.559 & \underline{0.1132} & 0.1617 & \underline{0.1312} \\
\textit{Null CVPE} & 15.749 & 0.5280 & 0.4269 & 0.9028 & 0.4048 & 0.2406 & 0.1862 & 0.4200 & 191.8 & 0.00393 & 0.00164 & 0.06250 & 2.559 & 0.2094 & 0.2366 & 0.2334 \\
\bottomrule
\end{tabular}%
}
\vspace{-4mm}
\end{table*}

\subsection{Ego-camera Trajectory Estimation}

\noindent\textbf{Setup.} We train on the official Ego-Exo4D training split, which provides 1.02M pairs of a 49-frame exocentric video and its ego-camera trajectory. We test on 46.8K pairs sampled uniformly over the 1{,}067 official test takes, keeping pairs whose ground-truth camera is geometrically consistent with the video. All methods receive the same track of the camera wearer. We predict the upright Aria RGB pose in the exocentric camera frame and compare it with the ground truth directly, without any alignment or scale fitting.

As a geometric baseline, we follow EgoExo-WM~\cite{tran2026egoexowm}: we place the camera at the left eye of the PromptHMR~\cite{wang2025prompthmr} body and orient it with the face frame, rotated by a fixed face-to-camera offset estimated on the training set. We also compare with the same backbone fine-tuned to regress the camera pose directly from body features, and with two stronger regressors that add the scene feature and then the head pose. Details are in the Supp. Mat. Sec. D.

\noindent\textbf{Results.} As shown in \cref{tab:ego_traj}, a reconstructed body is a poor proxy for the ego camera: the PromptHMR eye is off by 32.7\,cm, and the face frame by $22^\circ$. Learning the camera pose from the same body features already halves the position error. Compared to the strongest regressor, our model reduces position error by 22\% and rotation error by 25\%. Unlike these baselines, our model also sees a crop of the head, which shows which way the head is facing, a cue that body features lack. The remaining error is mostly a constant offset per clip along the depth axis. Once this offset is removed, the position error drops from 9.7 to 2.3\,cm (Ctr.), so the camera motion within each clip is close to GT.
By attaching the other cameras to the estimated body (\cref{sec:tracking}), we can generate all six placements from real videos without any ground-truth camera poses (Supp.\ Mat.\ Sec.~E.3), including in-the-wild videos (Supp.\ Mat.\ Sec.~E.4).

\subsection{Model Analysis and Ablations}

\begin{table}[t]
      \centering
      \scriptsize
      \caption{\textbf{Target-view feature prediction.} Cosine similarity ($\uparrow$) between predicted and ground-truth DINOv3 features.\vspace{-2mm}}\setlength{\tabcolsep}{7pt}
      \begin{tabular}{lcc}
          \toprule
          Model & All & Unseen rooms \\
          \midrule
          CVPE, exo-only                & 0.8186 & 0.7191 \\
          + rendered prior              & 0.8276 & 0.7325 \\
          + synthetic multi-camera data & \textbf{0.8337} & \textbf{0.7511} \\
          \bottomrule
      \end{tabular}
      \label{tab:cvpe_quality}
      \vspace{-6mm}
  \end{table}

\noindent\textbf{CVPE representation quality.}
  We evaluate CVPE predictions using the cosine similarity between predicted and ground-truth DINOv3 features.
  \cref{tab:cvpe_quality} reports this metric on 7{,}480 EgoExo4D test pairs, of which 4{,}440 come from unseen rooms.
  Adding the rendered prior improves both, as it provides geometrically grounded information.
  Training with synthetic multi-camera data provides a further gain, with the improvement on unseen rooms being three times larger than that on
  the whole test set.
  The diverse synthetic viewpoints help CVPE generalize to new environments. See Supp. Mat. Sec. E.2 for qualitative results.

\noindent\textbf{CVPE ablation.} We compare the full model with DiTs retrained without CVPE (Tab.~\ref{tab:ablation}, middle), both evaluated on the same 400 RGB test clips as Tab.~\ref{tab:aria400_all}. CVPE improves all four object scores, FVD, and the translation error. Camera rotation can be recovered from distant structure alone, which the render largely covers, while translation needs correct parallax of nearby content, where the render is often incomplete and CVPE predicts the target-view layout.

\noindent\textbf{Synthetic data ablation.}
We also retrain the DiTs on real data only (\cref{tab:ablation}, middle).
Although this test set contains only the head-mounted camera, synthetic data still improves camera control, reducing the translation error and ATE by about 25\%.
Real data contains only head-mounted targets, while synthetic data pairs each exocentric video with cameras across the body, so the model learns to follow the camera condition instead of assuming a head-mounted view.
While synthetic data slightly worsens image and object scores and FVD, likely due to the domain gap, it enables diverse camera placements (Tab.~\ref{tab:synthetic266_grouped_cameras}), cutting rotation error on the synthetic placements by 72\% (Supp.\ Mat.\ Sec.~F).

\noindent\textbf{Conditioning design.}
To test each condition, we null it at test time (\cref{tab:ablation}, bottom).
The results show that the render mainly determines the camera rotation, and CVPE mainly provides the content of the target view.
\textit{Null render} barely changes the object scores, as CVPE still provides the content, but nearly doubles the rotation error.
\textit{Null CVPE} more than doubles the translation error and lowers the object scores even below those of \textit{w/o CVPE}.
This is because \textit{w/o CVPE}, trained without CVPE, learns to take the layout from the render and the caption, while \textit{Full} relies on CVPE for the layout and loses it when CVPE is removed.

\section{Conclusion}

We presented EgoWearGen, which generates egocentric videos for diverse wearable cameras from third-person videos. Under large viewpoint changes, the rendered geometry is too sparse to determine what the target view contains, but its semantics and layout can still be predicted from the exocentric video. Predicting them in feature space, together with explicit camera encoding, provides the guidance that sparse geometry lacks.
With learned trajectory estimation, EgoWearGen also generates egocentric views from in-the-wild third-person videos without calibration. 

\noindent\textbf{Limitations.} Our wrist training data lack object manipulation, and all exo training cameras are static. Using generated wrist views for hand-object interaction or policy learning, and moving exo cameras, remain future work.

\section*{LLM Usage Statement}
We used LLM-based assistants (Claude, Codex, and Gemini) to edit and refine content written by us. We used them to edit the text for grammar and clarity, check citation formatting, and debug and refine our code, including the scripts used to lay out figures. We also used them to polish the wording of the experimental analysis, claims, and conclusions, and to get reviewer-style feedback on drafts of the paper. The research ideas, method, experiments, and analysis were developed by us, and we checked all code, figures, results, and claims. Qwen3-VL is part of our method and is used to generate captions (Supp. Mat. Sec. B).

{
    \small
    \bibliographystyle{ieeenat_fullname}
    \bibliography{main}
}

\clearpage
\setcounter{page}{1}
\maketitlesupplementary
\appendix

\setcounter{figure}{0}
\setcounter{table}{0}
\setcounter{equation}{0}
\renewcommand{\thefigure}{S\arabic{figure}}
\renewcommand{\thetable}{S\arabic{table}}
\renewcommand{\theequation}{S\arabic{equation}}
\renewcommand{\theHfigure}{S\arabic{figure}}
\renewcommand{\theHtable}{S\arabic{table}}
\renewcommand{\theHequation}{S\arabic{equation}}

\section{Synthetic Data}
\label{sec:supp_synthetic}

\noindent\textbf{Scenes and humans.} The dataset contains 2{,}407 sequences, each pairing a different motion with a different Nfinite~\cite{nfinite} environment. Most environments are residential, such as bedrooms, kitchens, and offices, and about a fifth are public spaces such as cafés, restaurants, and libraries. The person wears simulated clothing and hair and is placed in the room with collision checking. We path-trace each sequence in Blender at 30\,fps for 269 frames (about 9\,s), and export RGB, per-frame camera poses, exo depth, and the body mesh.

\noindent\textbf{Exo cameras.} The four exo cameras are static and surround the person, one in each azimuth quadrant. Each is placed 2.3--3.3\,m from the person and 0.8--1.8\,m above the ground, aimed at the body, and required to see at least 20\% of it. They use a GoPro calibration from Ego-Exo4D~\cite{grauman2024ego}, matching the real exo cameras, and are rendered at $448{\times}784$.

\noindent\textbf{Body-mounted cameras.} All target cameras use the Aria~\cite{aria} fisheye calibration at $448{\times}448$. The Ego camera is centered between the eyes and faces forward. The Head camera perturbs this pose once per sequence, by up to $45^\circ$ in yaw and pitch, $20^\circ$ in roll, and a few centimeters in position, mimicking a loosely worn head mount. The Selfie camera hangs 0.6\,m in front of the face and looks back at it. The chest and wrist cameras are attached to fixed points on the body surface with 7\,cm clearance and tilted slightly inward, so they move with the body. We check every mount geometrically and reject cameras that end up inside the body.

\noindent\textbf{Training pairs.} Each sequence provides an exo--target combination for every pair of exo and target cameras, and we cut each combination into 49-frame clips. Since neighboring clips of the same combination are nearly identical, we keep only about half of them and sample 180K clips in total, with the same number for each target camera. Of these, 170{,}971 come from training sequences and 9{,}029 from the 120 held-out sequences.

\noindent\textbf{Renders and targets.} Point-cloud renders are computed as for real data, but from the ground-truth exo depth. Backface culling is applied to all points except those on the hands, so that fingers seen from behind are kept. Finally, we apply the Aria fisheye mask to all synthetic target videos, both for the generator and for the CVPE.

\section{Implementation Details}
\label{sec:supp_impl}

\noindent\textbf{Training data.} Real pairs come from the Ego-Exo4D~\cite{grauman2024ego} official training split, temporally subsampled by a factor of three. Each pair consists of one exo camera and the head-mounted Aria camera over 49 frames. We discard pairs whose point-cloud render is empty, which typically results from drifted camera poses, leaving 347{,}102 pairs. Synthetic pairs come from the 2,287 training sequences, and the remaining 120 sequences are held out for evaluation. Each sequence contains four static exo cameras and multiple body-mounted cameras: head-mounted (ego), head-mounted with a randomly perturbed mounting pose, front-facing selfie, chest, and wrist cameras. We sample 49-frame windows and exo--target combinations to obtain 170{,}971 training pairs. Captions contain a description of the exo view and a description of the target view, generated by Qwen3-VL-235B-A22B~\cite{qwen3technicalreport}. On the benchmark, captions follow the EgoX protocol~\cite{Kang_2026_CVPR}, and EgoX and our method receive identical captions. For in-the-wild videos, we generate the caption from the exocentric video and the geometric prior render.

\noindent\textbf{Point-cloud prior.} We separate dynamic from static points with the dynamic-object masks of ViPE~\cite{huang2025vipe}, which detects people, animals, vehicles, and balls from text prompts and tracks their masks through the video. Pixels inside these masks are treated as dynamic and all others as static.

\noindent\textbf{CVPE.} Exo and target videos are processed at $448{\times}784$ and $448{\times}448$. DINOv3 ViT-L/16 features are extracted on 13 of the 49 frames (every fourth frame), giving $28{\times}49$ exo tokens and $28{\times}28$ target tokens per frame. All features are standardized per channel with statistics from 4{,}096 training samples, and $\mathcal{L}_{\mathrm{feat}}$ is a Huber loss with $\beta{=}1$ in this standardized space. The decoder has 12 blocks of width 1024 with 16 heads and an MLP ratio of 4. Pl\"ucker rays are embedded by a two-layer MLP with 256 hidden units. Queries additionally carry a shared learned token. Each prior gate is $\tanh(g)$ with $g$ initialized to 1, and the output projection of each prior cross-attention is initialized to zero. Training takes about 4 hours on 64 A100 GPUs.

\noindent\textbf{Generator.} The DiT is trained at 49 frames on a $448{\times}1232$ canvas (exo $448{\times}784$, target $448{\times}448$), which gives 13 latent frames and $28{\times}28$ ego tokens per latent frame, matching the CVPE output grid. The adapter $C$ consists of a depthwise $3{\times}3$ convolution initialized as a binomial blur, followed by a zero-initialized linear projection to the DiT width, and is applied once at the input of each expert. The gate MLP takes the timestep embedding and has 256 hidden units. LoRA (rank 32, $\alpha{=}32$) is applied to the query, key, value, and output projections of every attention layer and to both feed-forward projections. Following Wan~\cite{wan2025}, the noise level $\sigma_t$ is obtained from a uniform grid $\sigma \in (0, 1]$ as $\sigma_t = s\sigma/(1+(s-1)\sigma)$ with $s{=}5$, and $t = T\sigma_t$ with $T{=}1000$. This concentrates training timesteps and sampling steps at high noise. The high-noise expert is trained on $t \geq 0.9T$ and the low-noise expert on $t < 0.9T$, with $\sigma$ drawn uniformly from the grid within each band. Following DiffSynth-Studio~\cite{diffsynth}, we weight the loss with $w(t) \propto \exp\!\big(-2\,((t - T/2)/T)^2\big)$, normalized to unit mean. For condition dropout, the null caption is the text embedding of an empty prompt, the null render is the VAE latent of a black video, and the null CVPE condition is zero, which turns the adapter off. Each expert takes about 3.5 days on 128 A100 GPUs, and the two experts are trained in parallel.

\noindent\textbf{Inference.} The high-noise expert is used for $t \geq 0.9T$ and the low-noise expert for $t < 0.9T$. We sample with 50 steps and flow shift 5.0. Classifier-free guidance with scale 5.0 is applied to the text prompt only: the unconditional branch uses the default Wan2.2 negative prompt and keeps all other conditions. Hyperparameters are listed in \cref{tab:supp_hparams}. Sampling a 49-frame clip at $448\times448$ takes about 14 minutes on a single A100 GPU, excluding preprocessing such as depth estimation, rendering, captioning, and CVPE prediction.

\begin{table}[h]
\centering
\footnotesize
\setlength{\tabcolsep}{5pt}
\begin{tabular}{lcc}
\toprule
 & CVPE & DiT expert \\
\midrule
Optimizer & AdamW & AdamW \\
$(\beta_1, \beta_2)$ & $(0.9, 0.95)$ & $(0.9, 0.999)$ \\
Weight decay & 0.05 & 0.01 \\
Peak LR & $2{\times}10^{-4}$ & $10^{-4}$ \\
LR schedule & cosine & constant \\
Warm-up steps & 750 & 100 \\
Grad.\ clipping & 1.0 & 1.0 \\
Batch size & 128 & 128 \\
Iterations & 7K & 9K \\
Precision & bf16 & bf16 \\
GPUs & 64 A100 & 128 A100 \\
Training time & ${\sim}$4\,h & ${\sim}$3.5\,days \\
\bottomrule
\end{tabular}
\caption{Training hyperparameters.}
\label{tab:supp_hparams}
\end{table}

\section{Evaluation Metrics}

\noindent\textbf{Setup.} Following the benchmark in EgoX~\cite{Kang_2026_CVPR}, we evaluate all methods on the same 387 Seen and 100 Unseen Ego-Exo4D~\cite{grauman2024ego} clips. These counts already exclude one clip whose exocentric video is in portrait orientation. Each evaluated ego video contains 49 aligned RGB frames at $448{\times}448$. We use every frame without boundary cropping or fisheye masking. PSNR, SSIM, and LPIPS are computed at the original resolution. Frame scores are averaged within each clip and then uniformly across the split. EgoX has not released its evaluation code, and the available information suggests that it computes PSNR on the luminance channel and FVD on a subset of frames, while we compute PSNR in RGB and FVD on all 49 frames. We therefore do not copy the reported EgoX numbers, which differ from ours by about 1.1\,dB in PSNR, and instead generate EgoX outputs with the released model and inference settings and score all methods with the same evaluator. The Grounded-Exo2Ego authors~\cite{groundedexo2ego2026} use the same evaluator on their generated videos.

\noindent\textbf{Image quality.} PSNR and SSIM are computed over all three RGB channels with a data range of 255. PSNR uses the mean squared error over all pixels and channels in each frame. We cap the score at $120\,$dB when two frames are identical. SSIM follows Wang et al.~\cite{wang2004image} and uses the scikit-image implementation with an $11{\times}11$ Gaussian window, $\sigma=1.5$, and \texttt{use\_sample\_covariance=False}. The channel scores are averaged. LPIPS~\cite{zhang2018unreasonable} uses the official v0.1 weights with an AlexNet backbone and RGB inputs scaled to $[-1,1]$. CLIP-I is the cosine similarity between $\ell_2$-normalized projected image embeddings from CLIP ViT-B/32~\cite{radford2021learning}, using its official image processor.

\noindent\textbf{Object consistency.} We segment and track the ground-truth and generated videos independently using SAM~2.1 Hiera-Large~\cite{ravi2025sam}. SAM discovers masks every eight frames. At each discovery frame, it samples a $32{\times}32$ grid of point prompts to generate candidate masks. We keep candidates with predicted IoU above 0.8 and stability score above 0.95, then remove duplicate boxes using NMS with a threshold of 0.7. We do not use multiscale crops. A candidate must cover between 200 pixels and 25\% of the frame. Candidates are processed in decreasing order of area and start a new track only when their mask IoU with every active track is at most 0.5. During tracking, masks smaller than 200 pixels are not scored. Each bounding-box crop is resized to $224{\times}224$ without preserving its aspect ratio and normalized with ImageNet statistics. Its appearance descriptor is the $\ell_2$-normalized CLS feature from DINOv3 ViT-L/16 pretrained on LVD-1689M~\cite{simeoni2025dinov3}. In every frame, we keep candidate pairs with cosine similarity of at least $\tau_{\mathrm{sim}}=0.9$ and solve a one-to-one Hungarian assignment that maximizes the number of matches first and their total similarity second.

For each match, Location Error is the Euclidean distance between bounding-box centers, IoU is bounding-box IoU, and Contour is mask IoU in image coordinates. We average these values within each clip and then over clips with at least one match. A matched-only average can favor a method that matches only a few easy clips, so we also include match coverage. Let $n_{\mathrm{obj}}$ be the number of clips with at least one match, let $N$ be the total number of clips, and define $c=n_{\mathrm{obj}}/N$. With image diagonal $D=448\sqrt{2}$, the main table reports
\begin{equation}
\begin{aligned}
  \mathrm{LocScore}_c &= c\,(1-\mathrm{LocErr}/D),\\
  \mathrm{IoU}_c &= c\,\mathrm{IoU},\\
  \mathrm{Contour}_c &= c\,\mathrm{Contour}.
\end{aligned}
\end{equation}
together with $c$. This is equivalent to assigning zero to a clip without a valid match.

\noindent\textbf{Video quality.} FVD~\cite{unterthiner2018towards} is computed from the 400-dimensional I3D features~\cite{carreira2017quo} using all 49 frames. RGB values are mapped to $[-1,1]$, and each frame is resized spatially to $224{\times}224$. Seen and Unseen FVD are computed separately. Temporal Flickering, Motion Smoothness, and Dynamic Degree are evaluated with the official VBench~0.1.5 implementation~\cite{huang2023vbench}. Generated and ground-truth clips are re-encoded identically with H.264 at CRF~0, YUV~4:4:4, and 30 fps. Since the raw VBench scores are no-reference measures, we report the absolute difference between each generated clip and its paired ground truth and then average these differences over the split. Motion Smoothness uses AMT-S~\cite{li2023amt}. Dynamic Degree uses RAFT~\cite{teed2020raft} to produce a binary dynamic or static decision. Thus, $\Delta$Dyn is the fraction of clips whose generated and ground-truth decisions differ.

\noindent\textbf{Camera motion.} 
\label{sec:camera_eval}
We apply the same per-clip calibration warp to the generated and ground-truth videos, producing a $448{\times}448$ pinhole video with a $90^\circ$ field of view. ViPE~\cite{huang2025vipe} estimates the intrinsics and a 49-pose trajectory from each video using the \texttt{lyra} pipeline with pose optimization enabled. The reference is the trajectory estimated by ViPE from the ground-truth video, not the recorded Aria poses. Both trajectories are anchored to their first frame and compared without scale or similarity alignment. RotErr is the mean geodesic rotation error in degrees, TransErr is the mean Euclidean translation error in ViPE's translation units, CamMC is the mean Frobenius distance between the anchored $3{\times}4$ poses, and ATE is the root-mean-square translation error.

ViPE can fail to return a trajectory or produce an isolated numerical jump for continuous egocentric videos due to minimal baseline and parallax. We rerun ViPE once when the first attempt fails. Nine clips still lack a complete trajectory for the ground truth or at least one method. On the remaining common set, we remove a clip for all methods if any generated trajectory has a path length above 100, a single-frame translation jump above 20, or a single-frame rotation jump above $120^\circ$. Path length and translation are measured in ViPE's translation units. This removes three additional clips. Complete static trajectories are retained. The final camera evaluation uses the same 375 Seen and 100 Unseen clips for every method, and all camera errors are averaged over this common set.

\section{Egocentric Camera Tracking}
\label{sec:supp_traj}

\noindent\textbf{Data.} The estimator is trained on all exo views of the official Ego-Exo4D~\cite{grauman2024ego} training split, about one million 49-frame clips. For evaluation, we sample 50K clips balanced across the 1{,}067 test takes, so that long takes do not dominate the metrics, and keep the 46.8K clips whose ground-truth camera is geometrically consistent with the video, \ie, the ground-truth camera center projects within 0.15 person heights (about 25\,cm) of the detected head, taking the median over the clip. We undistort each exo frame to a pinhole image before detection and cropping. We assume the camera wearer is known: we select the person track that contains the projected ground-truth camera center. The PromptHMR left eye baseline uses the same track, so the comparison does not depend on wearer detection.

\noindent\textbf{Head crops.} At our resolution, a head spans only 15--30 pixels, so the crop must be stable over time to be useful. We center the crop on the detected face keypoints, fall back to the top of the person box when the face is not visible, and smooth the boxes over the clip. For data augmentation, we randomly rescale and shift the crop and perturb its color, using the same perturbation for all frames of a clip.

\noindent\textbf{Training.} Fine-tuning the head-crop encoder without regularization makes training unstable, so we add stochastic depth and layer-wise learning-rate decay to its fine-tuned blocks, and maintain an exponential moving average of the weights during training, which we use for evaluation. Hyperparameters are listed in \cref{tab:supp_traj_hparams}.

\noindent\textbf{Loss.} The training loss is
\begin{equation}
  \mathcal{L} = 0.5\,\mathcal{L}_{uv} + 2\,\mathcal{L}_{a} + \mathcal{L}_{m} + \mathcal{L}_{\mathbf{t}} + 2\,\mathcal{L}_{\mathbf{R}} + 0.5\,(\mathcal{L}^{\mathrm{rel}}_{\mathbf{t}} + \mathcal{L}^{\mathrm{rel}}_{\mathbf{R}}).
  \label{eq:supp_traj_loss}
\end{equation}
$\mathcal{L}_{uv}$ is the error of the projected camera center, normalized by the crop size. Following the depth decomposition $\log z_t = r + a + m_t$ in the main paper, $\mathcal{L}_{a}$ supervises the clip-mean log-depth and $\mathcal{L}_{m}$ the per-frame deviation from it. $\mathcal{L}_{\mathbf{t}}$ is the metric position error, and $\mathcal{L}_{\mathbf{R}}$ the geodesic rotation error. All translation terms use a Huber loss. The relative terms $\mathcal{L}^{\mathrm{rel}}_{\mathbf{t}}$ and $\mathcal{L}^{\mathrm{rel}}_{\mathbf{R}}$ compare the motion from frame $i$ to frame $i{+}k$, expressed in the camera frame of $i$, for $k \in \{1, 2, 4, 8\}$ with weights decreasing by half.

\noindent\textbf{Baselines.} The direct regressor uses the same temporal transformer and body inputs as our model and outputs the camera position and rotation directly. The two stronger regressors add the frozen DINOv2 feature of the full frame, and then the head position and rotation of the PromptHMR body, with the position predicted as a clip-level offset plus per-frame motion.

\noindent\textbf{Metrics.} All errors are metric and computed without any trajectory alignment, since the generator needs the absolute camera pose in the exo frame. Pos.\ and ARE are the mean position and geodesic rotation errors over all frames. Ctr.\ is the position error after subtracting each clip's mean position offset from the prediction, which measures the trajectory shape. ATE is the root-mean-square position error over all frames. Unlike the usual definition, no alignment is applied. RPE-T and RPE-R are the translation and rotation errors of the relative motion between consecutive frames, which measure the accuracy of frame-to-frame motion.

\begin{table}[h]
\centering
\footnotesize
\setlength{\tabcolsep}{5pt}
\begin{tabular}{lc}
\toprule
Optimizer & AdamW, weight decay 0.05 \\
Batch size & 1{,}024 \\
Epochs & 50, cosine, 500 warm-up steps \\
LR (new layers / backbone) & $2{\times}10^{-4}$ / $2{\times}10^{-5}$ \\
LR decay (crop encoder) & 0.75 per block \\
Stochastic depth / dropout & 0.1 / 0.1 \\
EMA decay & 0.999 \\
GPUs & 8 A100, ${\sim}$13.5\,h \\
\bottomrule
\end{tabular}
\caption{Hyperparameters of the ego-camera estimator.}
\label{tab:supp_traj_hparams}
\end{table}

\begin{figure}[h]
\centering
\includegraphics[width=\columnwidth]{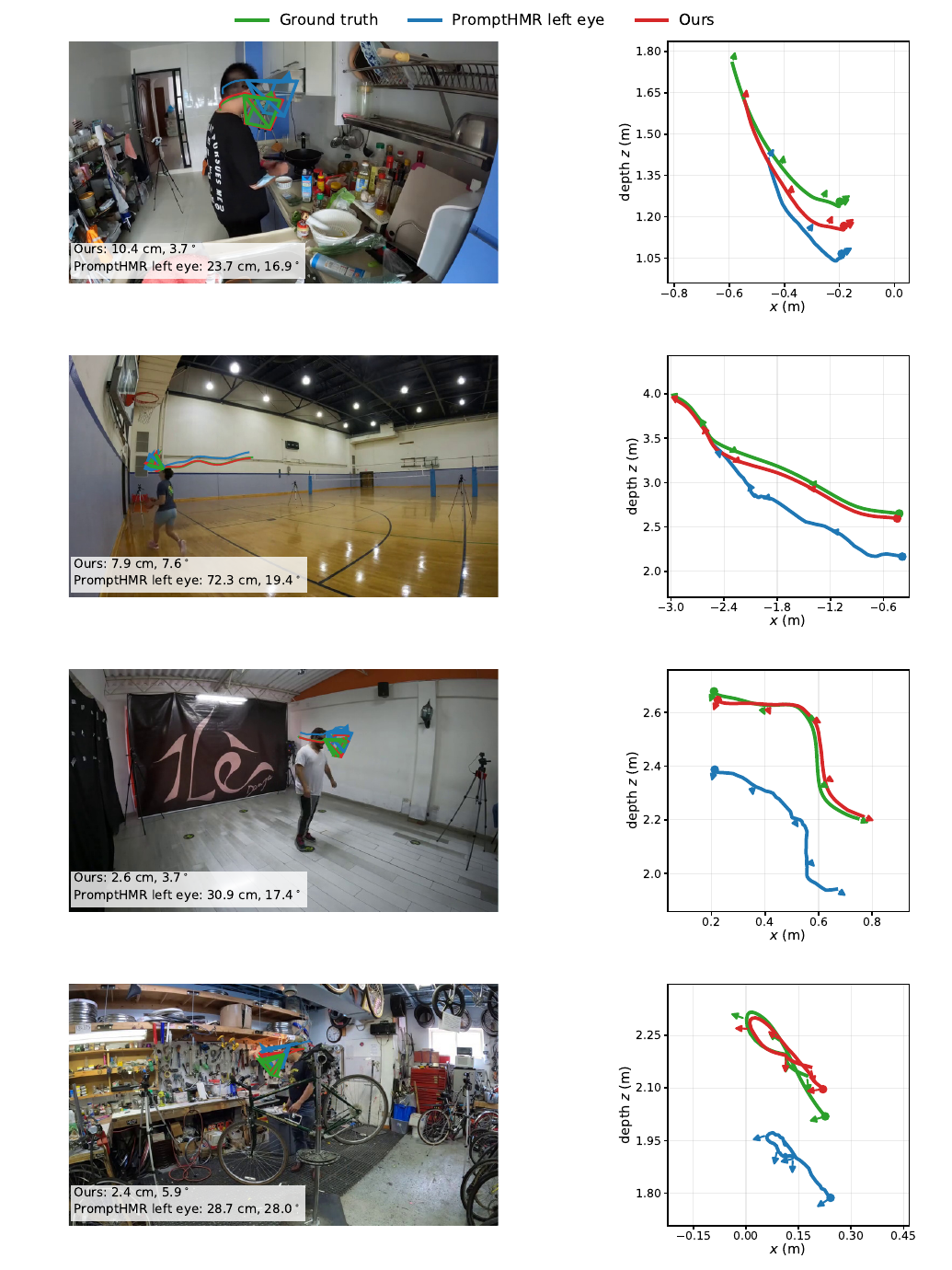}
\caption{\textbf{Ego trajectories on test clips.} Left: the exocentric frame with the ego cameras drawn as frustums and their trajectories projected onto the image. Right: top-down view in the exocentric camera frame, where depth increases away from the exocentric camera. Dots mark the first frame and arrows show the viewing direction. Errors are averaged over the clip.}
\label{fig:ego_traj_viz}
\end{figure}

\noindent\textbf{Qualitative results.} Fig.~\ref{fig:ego_traj_viz} shows four test clips. The top two have position errors close to our test average, and the bottom two contain sharp turns. In all four, the PromptHMR left eye sits closer to the exocentric camera than the ground truth for most of the clip, and its viewing direction is off by $17^\circ$ to $28^\circ$. In the second clip, it is off by 72\,cm. Our camera stays close to the ground truth, and our trajectory reproduces its shape, including the sharp turns in the bottom two clips. In the top two clips, most of our remaining error is a small offset along the depth axis, which is the per-clip depth offset discussed in Sec.~4.3 of the main paper.

\section{Additional Qualitative Results}

\subsection{Synthetic Diverse Camera Placements}

\begin{figure*}[h]
  \centering
  \includegraphics[width=\textwidth]{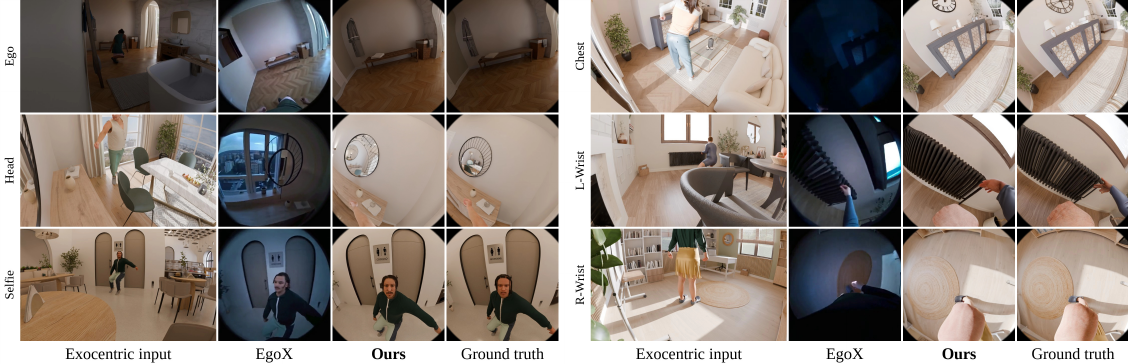}
  \caption{\textbf{Qualitative comparison across camera placements} on the scene-disjoint synthetic split (Tab. 2 in the main paper). Each row shows one frame for a different camera placement and scene. EgoX, designed for head-mounted views, often produces dark frames and renders a wrong viewpoint, \eg, a different part of the room (head), and places the person at the wrong scale and pose in the selfie view. Ours follows each target camera and recovers the scene layout and the wearer's hands seen from it.}
  \label{fig:qual_synthetic}
\end{figure*}

\Cref{fig:qual_synthetic} compares EgoX and our method on one clip per placement. EgoX was trained on head-mounted views only, and this shows in its outputs. For the Ego camera, it gets roughly the right part of the room, but the view is tilted. For every other mount, it still produces something that looks like a head-mounted view. With the Head camera, it looks straight ahead at a window, while the ground-truth camera points down at the mirror and the sideboard. In the selfie view, the wearer is small, off-center, and distorted, and the chest and right-wrist views are almost black.

Our results follow the target camera in every case. The arm reaching into the Head view, the wearer in the selfie view, and the furniture seen from the chest all appear where they should. The wrist views are harder because the hand is so close to the camera, but our model still recovers it, along with the radiator and the rug the wearer is touching.

\subsection{CVPE Qualitative Results}

\begin{figure*}[h]
    \centering
    \includegraphics[width=\textwidth]{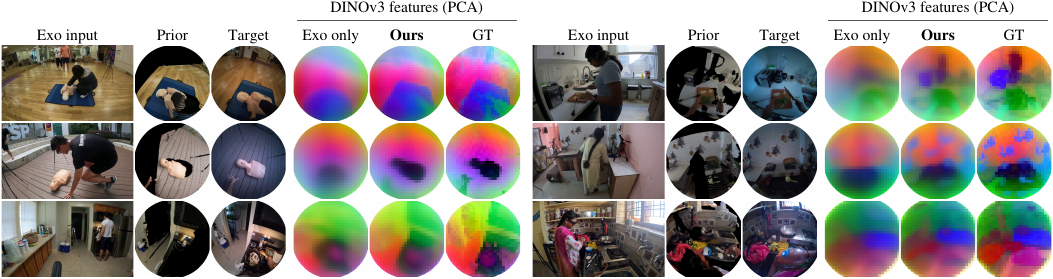}
    \caption{\textbf{CVPE predictions in unseen rooms.}
    For each example, we show the exo input, the rendered prior, the target view, and PCA visualizations of DINOv3 features predicted by the exo-only variant, predicted by CVPE (Ours), and extracted from the target view (GT).
    In each example, PCA is fit on the GT features and applied to both predictions.}
    \label{fig:cvpe_qualitative}
\end{figure*}

\Cref{fig:cvpe_qualitative} compares target-view features predicted by the exo-only variant and by CVPE in rooms unseen during training.
The exo-only prediction collapses to a smooth layout of floor, walls, and counters.
CVPE recovers object-level structure such as the CPR mannequin, the blender and cutting board, and the wall decorations, and places it where it appears in the target view.

\subsection{Real Videos with Estimated Cameras}

\begin{figure*}[h]
  \centering
  \includegraphics[width=\textwidth]{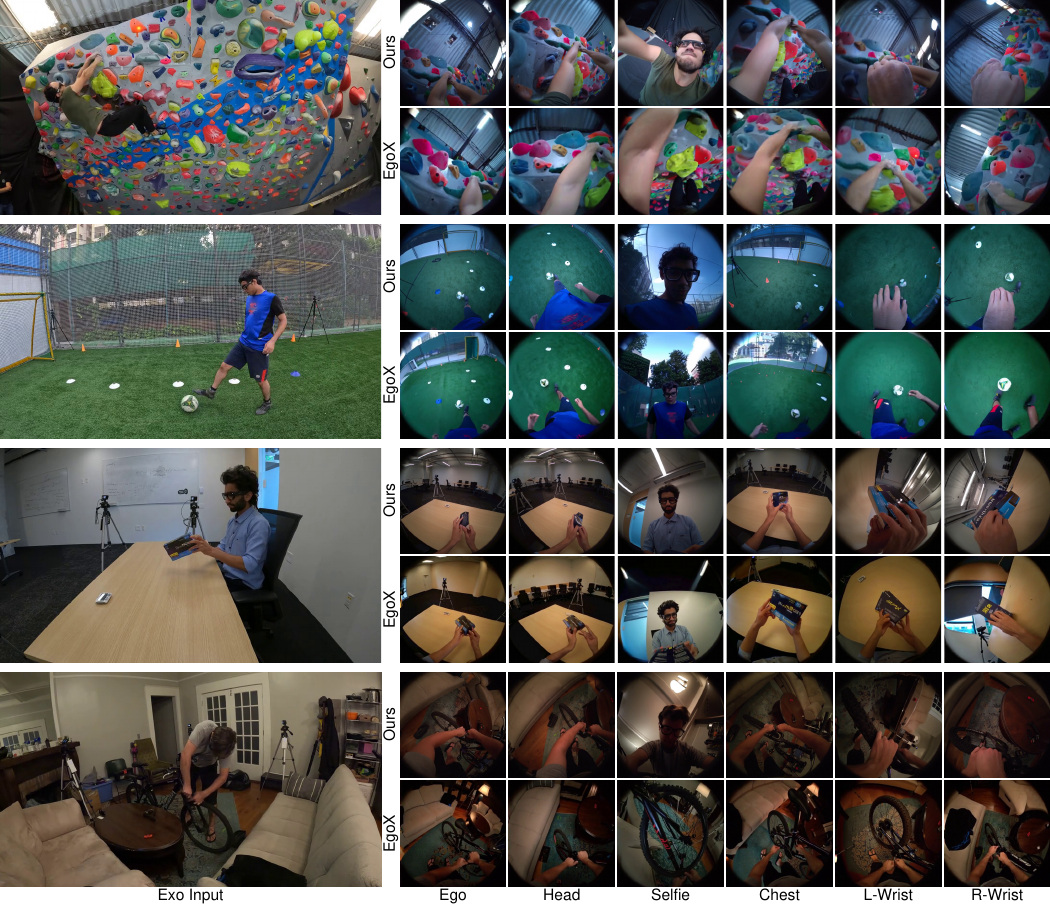}
  \caption{\textbf{EgoX and our method on real Ego-Exo4D videos for all six placements.} The camera trajectories of all mounts are estimated from the exocentric video, and both methods receive the same target cameras. Ground truth exists only for the head-mounted camera.}
  \label{fig:real_vs_egox}
\end{figure*}

\Cref{fig:real_vs_egox} runs EgoX and our method on real exocentric videos, with the camera trajectories estimated by our tracker. For the Ego and Head cameras, both give reasonable results. The wrist and selfie cameras show where they differ.
EgoX was trained only on head-mounted views, and its wrist outputs still look like a head camera looking down at the arms or legs. In the soccer example, its left and right wrist views are almost the same. Our wrist views show the back of the hand up close and are rotated the way a wrist camera would be.
For the selfie camera, our model shows the wearer's face up close in all four examples. EgoX shows no face for the climber and the person repairing the bike, and the whole upper body from a distance for the soccer player.
Since there is no ground truth for these cameras, the figure only shows whether each view looks like it comes from the right mount. Tab. 2 of the main paper evaluates these placements quantitatively on synthetic data.

\subsection{In-the-Wild Results}
\label{supp:itw}

\begin{figure*}[t]
\centering
\includegraphics[width=\textwidth]{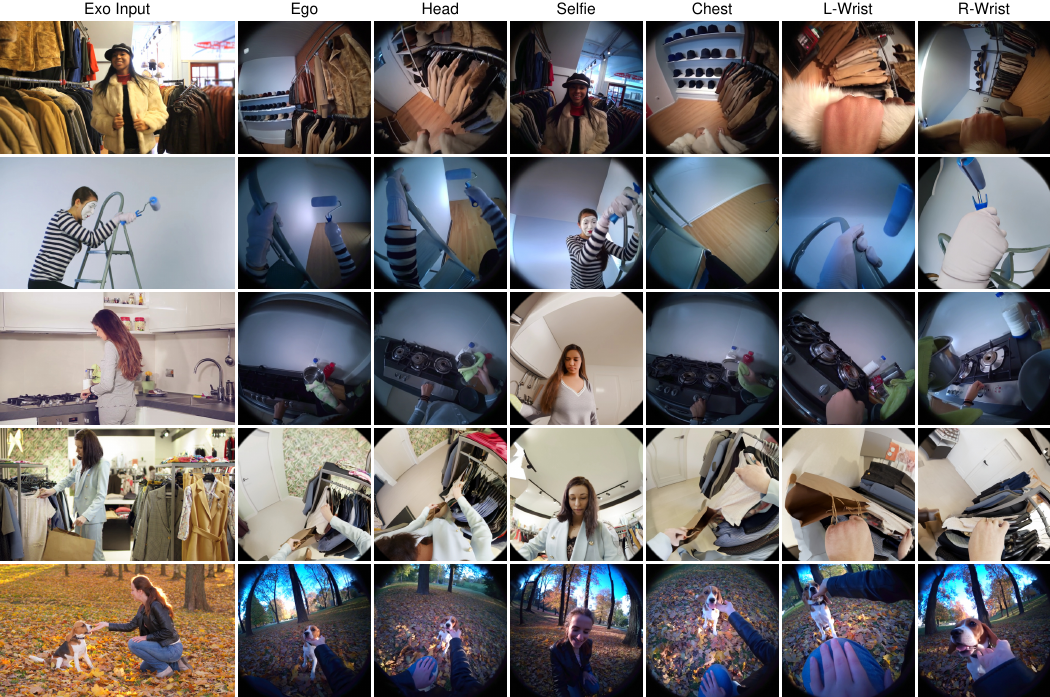}
\caption{\textbf{In-the-wild results.} Each row shows a frame of a stock video and the six views generated by EgoWearGen. The videos come from outside Ego-Exo4D and have no camera calibration.}
\label{fig:itw_supp}
\end{figure*}

Fig.~\ref{fig:itw_supp} shows results on stock videos from the internet. These videos come from outside Ego-Exo4D and have no camera calibration or egocentric recordings. We estimate the focal length of the exocentric camera with MoGe-2~\cite{wang2026moge} and its depth as in Sec.~3.2, estimate the head camera with our tracker (Sec.~3.4 of the main paper), and attach the other cameras to the body recovered by PromptHMR~\cite{wang2025prompthmr}. The generated views keep the scene and the objects of the input, and the hands perform the same action in every view, such as painting with a roller on a ladder, turning the stove knob, picking clothes from a rack, or feeding a dog. The Selfie view shows the face from the front even when the input shows it only from the side, as in the kitchen, painting and dog clips.

\subsection{Camera Control Beyond Body Mounts}
\begin{figure*}[t]
\centering
\includegraphics[width=\textwidth]{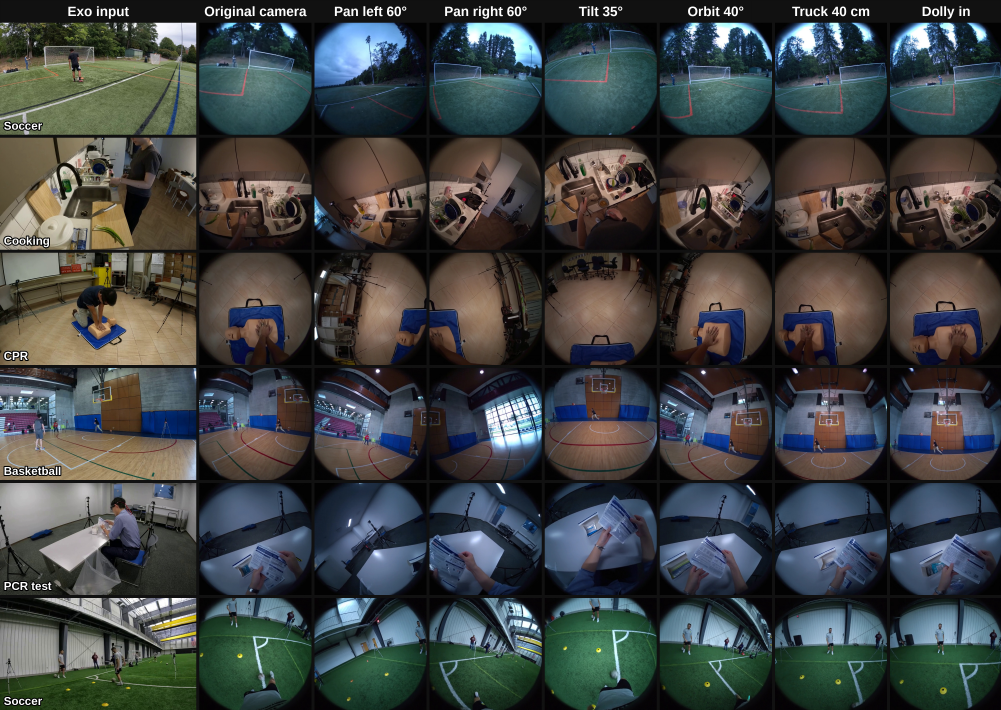}
\caption{\textbf{Camera control beyond body mounts.} EgoWearGen is trained only on body-mounted cameras but also follows common camera moves. Each row shows the exocentric input, our result at the original head camera, and our results for each move at the last frame.}
\label{fig:camctrl}
\end{figure*}

EgoWearGen is trained only with body-mounted target cameras. We find that it also handles the camera moves common in camera-controllable video generation~\cite{he2025cameractrl}, such as pan, tilt, orbit, truck, and dolly. All moves start from the head camera with its orientation fixed to the first frame and reach their full extent at the last frame. A pan turns the camera by 60° and a tilt by 35°, upward if the head already looks steeply down. An orbit rotates the camera by 40° around the gaze point. A truck shifts it sideways by 40\,cm, and a dolly moves it forward by 20\% of the gaze distance in close scenes and by up to 50\,cm in large ones. Orbits and trucks go toward the exocentric camera. We only change the target camera, its prior, and the egocentric part of the caption. \cref{fig:camctrl} shows that the generated videos follow these moves. After a pan, the model generates parts of the scene the head camera never saw, such as the stands in the soccer hall. A truck or dolly changes the view with the expected parallax, \eg, the corner marking on the soccer field shifts and the sink in the kitchen gets larger.

\section{Synthetic Data and Camera Control}

To measure what synthetic data adds, we retrain the generator on real data only and keep everything else fixed, including the CVPE model, which is still trained on real and synthetic data. We compare this model with the full model on the test sets of Tabs.~2 and~3 of the main paper. They contain 266 synthetic targets and 1{,}200 real Aria targets, which are 400 clips seen by the RGB, SLAM-L and SLAM-R cameras. Following the filter in \cref{sec:camera_eval}, we keep a target only if ViPE returns a valid trajectory for the ground truth and both predictions. This leaves 157 synthetic and 1{,}176 real targets (Tab.~\ref{tab:syn_camera}). Synthetic data lowers the camera error on both test sets. On the real Aria cameras, the median rotation error drops from 1.32° to 1.06°. In real data the target camera always sits on the glasses and moves with the head. Synthetic data adds many camera placements with exact poses, which teaches the generator to rely on the camera input instead of a fixed head view. The gap is larger on the synthetic test set (7.6° vs.\ 27.3° mean rotation error), whose camera placements and rendered scenes the real-only generator has never seen during training.

\begin{table}[H]
\centering
\small
\setlength{\tabcolsep}{3pt}
\resizebox{\linewidth}{!}{%
\begin{tabular}{llccccc}
\toprule
Test set & Method & RotErr$\downarrow$ & TransErr$\downarrow$ & CamMC$\downarrow$ & ATE$\downarrow$ & Med.\ RotErr$\downarrow$ \\
\midrule
\multirow{2}{*}{Real Aria (1176)} & \textit{w/o syn.} & 3.290 & 0.1671 & 0.2096 & 0.1975 & 1.324 \\
 & \textit{Full} & \textbf{3.047} & \textbf{0.1159} & \textbf{0.1541} & \textbf{0.1372} & \textbf{1.063} \\
\midrule
\multirow{2}{*}{Synthetic (157)} & \textit{w/o syn.} & 27.282 & 0.7008 & 1.0335 & 0.7860 & 14.693 \\
 & \textit{Full} & \textbf{7.571} & \textbf{0.3383} & \textbf{0.4156} & \textbf{0.3840} & \textbf{1.503} \\
\bottomrule
\end{tabular}}
\caption{\textbf{Effect of synthetic training data on camera accuracy.} \textit{w/o syn.}\ retrains the generator on real data only. Both models are evaluated on the test sets of Tabs.~2 and~3 of the main paper. Real Aria pools the RGB, SLAM-L and SLAM-R targets of the 400 clips, and Synthetic pools all six placements. Errors compare ViPE trajectories of the generated and ground-truth videos. Numbers in parentheses are the targets left after the filter in \cref{sec:camera_eval}, which keeps a target only if ViPE returns a valid trajectory for the ground truth and both predictions. RotErr, TransErr, CamMC and ATE are means, and Med.\ RotErr is the per-target median.}
\label{tab:syn_camera}
\end{table}

\end{document}